\documentclass{article} %
\PassOptionsToPackage{table}{xcolor}
\usepackage{iclr2027_conference,times}
\iclrfinalcopy

\usepackage[utf8]{inputenc} %
\usepackage[T1]{fontenc}    %
\usepackage{hyperref}       %
\usepackage{url}            %
\usepackage{booktabs}       %
\usepackage{amsfonts}       %
\usepackage{nicefrac}       %
\usepackage{microtype}      %

\usepackage[table]{xcolor}
\usepackage{array}   %
\usepackage{amsmath}
\usepackage{amssymb}
\usepackage{stmaryrd}
\usepackage{graphicx}
\usepackage{algorithm}
\usepackage{wrapfig}
\usepackage{algorithmic}
\usepackage{float} %
\usepackage{multirow}
\usepackage{caption}
\usepackage{subfigure} %
\usepackage{enumitem}

\newcommand{\img}{\text{img}}
\newcommand{\txt}{\text{txt}}
\newcommand{\rank}{\text{rank}}

\newcommand{\cmark}{\checkmark}

\DeclareMathOperator*{\argmin}{arg\,min}

\title{Adapt Part of the Way: Class Text as a Prior\\for Few-Shot Self-Supervised Vision Models}

\author{Daniel Shalam \& Simon Korman \\
Department of Computer Science\\
University of Haifa\\
Haifa, Israel
}

\begin{document}

\maketitle
\begin{abstract}
Few-shot classification with vision-language models is dominated by jointly trained encoder pairs such as CLIP, whose shared image-text space allows an image to be compared directly with text. Self-supervised vision encoders such as DINOv3 now give stronger visual representations than the CLIP image tower, but they have no text tower: they are adapted from the support images alone and ignore the class name, a prior about the class that does not depend on which, or how many, support images are available. We introduce TAP (Text-Anchored Partial transport), which supplies this prior to a self-supervised encoder using only few-shot supervision. TAP aligns the class-name embeddings of an independently pre-trained text encoder to the visual space with a closed-form orthogonal alignment estimated from the support prototypes, trains a lightweight residual map from support images onto their aligned class names, and applies the map only part of the way at inference: the query moves a fraction of the way toward the map's output while each class name moves the complementary fraction toward its support mean. Adapting part of the way is what makes the learned map useful. We evaluate TAP at 1 to 16 shots against linear probes and few-shot adapters developed for CLIP, on several self-supervised image encoders and several text encoders. On ImageNet, its distribution-shifted variants and the standard 11-dataset few-shot benchmark, TAP outperforms a linear probe, by 10.0 points at 1 shot on ImageNet, with the largest gains in the low-shot regime and under distribution shift, and it does so with frozen encoders, a single short training run and no validation labels. Text-only encoders also supply this prior, which on ImageNet strengthens with their size, while text encoders trained with images, such as CLIP and SigLIP2, provide the strongest prior at low shot. A stronger text encoder improves TAP with the vision model frozen. Class names, which self-supervised adaptation has so far discarded, are thus a valuable source of accuracy, and TAP delivers it at negligible inference cost. Code is available at \url{https://github.com/DanielShalam/TAP}.
\end{abstract}

\section{Introduction}
\label{sec:intro}

Few-shot image classification with vision-language models is dominated by \emph{jointly trained} encoder pairs, most prominently CLIP~\citep{clip-icml21}. Because images and class names are embedded into a shared space, classification reduces to comparing an image feature with text prototypes built from prompts. A large family of adapters refines this space from a few labeled images by tuning prompts~\citep{coop-ijcv22}, caching support features~\citep{tip-adapter-eccv22}, or adding small feature and logit modules~\citep{clip-adapter-iccv21,cafo-cvpr23,clap-fs-adapt-cvpr24}. All of them inherit one constraint. The image encoder and the text encoder come as a fixed pair, and the quality of the classifier is bounded by the quality of that pair.

In parallel, \emph{self-supervised} vision encoders~\citep{oquab2024dinov2,capi2025,simeoni2025dinov3} need no paired captions, so they train on larger and more varied image collections, and their frozen features now surpass the CLIP image tower on few-shot classification. A linear classifier on frozen features (a \emph{linear probe}) trained on DINOv3-B outperforms the same probe on the CLIP-B/16 image encoder by 7.8 points on 16-shot ImageNet and by 11.3 points under distribution shift. These encoders, however, have no text tower, so standard adaptation uses the support images only~\citep{tian2020rethinking,chen2019closer} and discards the class names. We ask what class names can contribute to a strong self-supervised encoder that was never trained alongside a text encoder, and how they should be used. Concretely, can the semantic geometry of an \emph{independently pre-trained} text encoder be aligned with a vision-only feature space, and does it help where the support images alone fall short, at low shot and under distribution shift?

The closest existing approach is LFA~\citep{lfa-iccv23}, which estimates an orthogonal map between the image and text features of the support pairs and classifies by the nearest class name. Developed for CLIP's own two towers, it improves accuracy there, but on frozen DINOv3 features it does not reach a tuned linear probe at any shot count on the eleven-dataset mean. Our approach departs from LFA already in how the map is estimated: in closed form from the $C$ class prototypes (an Orthogonal Procrustes problem~\citep{schonemann1966procrustes,maiorca2023latent}), which places the class names in the visual space with the distances between them preserved and needs a single image per class. The aligned class names then act as a prior. The text encoder fixes how the classes are arranged relative to one another, and the support images fix only where that arrangement sits. At 1 shot, assigning a query image to its nearest aligned class name outperforms the linear probe by more than 7 points on ImageNet and under distribution shift; at 16 shots the class names alone fall behind, but moving each part of the way toward its class support mean, still in closed form, restores the lead under shift with no trained parameters. The gain is largest where the support images are least informative, at 1 shot and under distribution shift, which is the pattern a text prior should produce.

As the number of support images grows, the aligned class names alone fall behind the linear probe, and the natural next step is to learn a map that carries image features toward their aligned class names and classify by the nearest class name after the move. Used in this way, the map degrades accuracy: at 16 shots every training objective we tried falls short of the linear probe on ImageNet and by a wide margin under distribution shift, where fitting the support set is known to reduce accuracy under shift~\citep{kumar2022finetuning}. As our experiments show, the remedy is to apply the map only partially. Moving each query image a fraction $\tau$ of the way toward the map's output, and each class name the complementary fraction toward its support mean, keeps part of the text prior in the classifier and outperforms the linear probe both in distribution and under shift over a wide range of $\tau$, for every training objective we tried. The transport fraction, not the training objective, is the design variable that matters.

These observations lead us to a method we term \emph{TAP} (Text-Anchored Partial transport), illustrated in Fig.~\ref{fig:train_inference}. Class names are first aligned to the visual space with the closed-form orthogonal map (step 1), a small residual map is then trained on the support pairs to carry image features toward their aligned class names (step 2), and at inference the query image and the class names are each transported part of the way and compared (step 3). Both the vision and the text encoder stay frozen, and adaptation is one short training run on cached features. The transport fraction and the weight of the text prior follow a closed-form schedule that requires no validation labels, while a variant that selects them on a validation split is reported alongside throughout.

\textbf{Contributions.} (i) We show that class names from an independently pre-trained text encoder are an effective prior even for a strong self-supervised vision encoder: a closed-form alignment alone already outperforms a linear probe at 1 shot and, with the class names moved part of the way toward their support means, under distribution shift at every shot count. (ii) We identify \emph{partial transport} as the decisive design choice: a map trained to carry images to their class names underperforms the linear probe when applied fully and outperforms it when applied partially, for every training objective we tried. (iii) We introduce TAP, a practical method with frozen encoders, a single short training run and no validation labels, which gains 10.0 points over a linear probe at 1 shot on ImageNet, 4.7 points at 1 shot over eleven datasets and 2.0 points under distribution shift at 16 shots.

\section{Method}
\label{sec:method}

\begin{figure}[t]\vspace{-1pt}
    \centering
    \captionsetup{width=0.95\textwidth}
    \includegraphics[width=\textwidth]{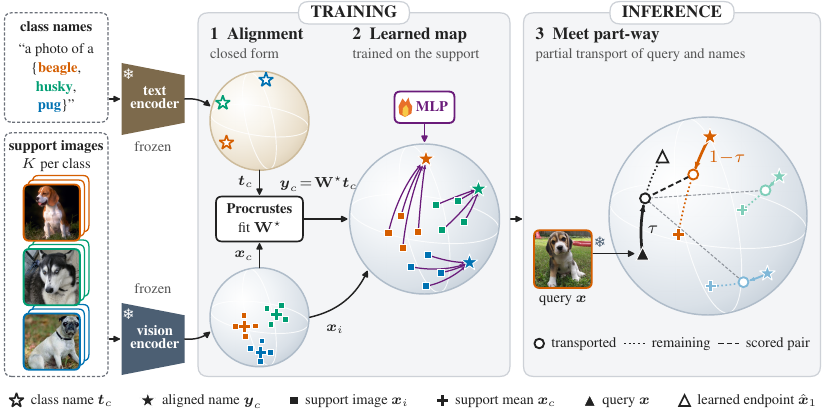}
    \caption{\textbf{TAP workflow.}
Frozen text and self-supervised vision encoders embed the class names and the $K$ support images in separate spaces. (1) Orthogonal Procrustes (OP) maps each text feature $\boldsymbol{t}_c$ into the visual space in closed form, $\boldsymbol{y}_c=\mathbf{W}^\star\boldsymbol{t}_c$, preserving mutual distances. (2) A residual map, a small MLP, learns on the support to move image features toward the aligned names. (3) At inference the query $\boldsymbol{x}$ moves a fraction $\tau$ toward the learned endpoint and each $\boldsymbol{y}_c$ moves $1-\tau$ toward its support mean $\boldsymbol{x}_c$. The cosine of the two is mixed with $\langle\boldsymbol{x},\boldsymbol{y}_c\rangle$ by $\alpha$, both scalars read off the support (Sec.~\ref{sec:inference}).}
    \vspace{-2pt}
    \label{fig:train_inference}
\end{figure}

\paragraph{Setup.}
A few-shot task provides $K$ labeled images per class for $C$ classes, together with the class names. Let $f_{\img}$ be a frozen self-supervised vision encoder and $f_{\txt}$ a frozen text encoder, of output dimensions $D_{\img}$ and $D_{\txt}$. The two were never trained together, so their feature spaces are not comparable. For image $\boldsymbol{s}$ with label $\boldsymbol{l}$ we use unit-normalized features
\begin{equation}
\label{eq.x_and_y}
\boldsymbol{x} = \frac{f_{\img}(\boldsymbol{s})}{\|f_{\img}(\boldsymbol{s})\|}
\quad \text{and} \quad
\boldsymbol{t} = \frac{f_{\txt}(\hat{\boldsymbol{l}})}{\|f_{\txt}(\hat{\boldsymbol{l}})\|},
\end{equation}
where $\hat{\boldsymbol{l}}$ is a fixed prompt template containing the class name (Appendix~\ref{sec:imp_det}). A vision-only classifier uses only the image features; our method, TAP (Text-Anchored Partial transport), also uses the $C$ class-name features $\boldsymbol{t}_c$, in three components (Fig.~\ref{fig:train_inference}, Algorithms~\ref{alg:train} and~\ref{alg:infer}): a closed-form orthogonal map that places the class names in the visual space (Sec.~\ref{sec:op}), a map learned on the support examples that moves image features toward their class names (Sec.~\ref{sec:flow}), and an inference procedure that transports queries and class names only partially along that map (Sec.~\ref{sec:inference}).

\subsection{Aligning the class names with the visual space}
\label{sec:op}

\begin{figure}[!ht]
    \centering
    \includegraphics[width=\linewidth]{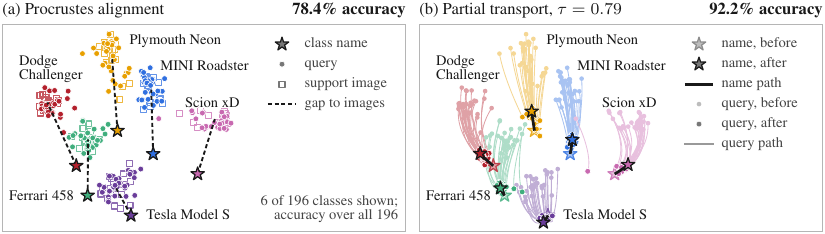}
    \caption{\textbf{Alignment alone (a) and partial transport (b)} on 16-shot StanfordCars, frozen DINOv3-B image features and CLIP-B/16 class names, 6 of 196 classes in one fixed PCA projection, chosen among the 30 with the largest angle between name and support mean. (a) Procrustes places the class names (stars) in the image space but far from their images (dashed lines): 78.4\% accuracy by nearest class name. (b) Each query moves a fraction $\tau$ toward the learned map's output (thin lines) and each class name the complementary fraction toward its class support mean (thick lines), at the scheduled $\tau{=}0.79$: 92.2\% accuracy, against 91.0\% for a validated linear probe.}
    \label{fig:teaser}
\end{figure}

The image features $\boldsymbol{x}$ and the text features $\boldsymbol{t}$ live in different spaces, which may even differ in dimension. Let $\boldsymbol{x}_c$ be the normalized mean of the $K$ support features of class $c$ and $\boldsymbol{t}_c$ the normalized embedding of its prompt, stacked as rows of $\mathbf{X}\in\mathbb{R}^{C\times D_\img}$ and $\mathbf{T}\in\mathbb{R}^{C\times D_\txt}$. We estimate the semi-orthogonal map that best lays the text prototypes onto the image prototypes,
\begin{equation}
\label{eq:op}
\mathbf{W}^\star =
\argmin_{\mathbf{W}\in\mathbb{R}^{D_\img\times D_\txt}}
\left\|\mathbf{T}\mathbf{W}^\top-\mathbf{X}\right\|_F^2
\quad \text{s.t.}\quad
\mathbf{W}^\top\mathbf{W}=\mathbf{I}_{D_\txt},
\end{equation}
whose solution is $\mathbf{W}^\star=\mathbf{V}\mathbf{U}^\top$ for the thin SVD $\mathbf{X}^\top\mathbf{T}=\mathbf{V}\boldsymbol{\Sigma}\mathbf{U}^\top$~\citep{schonemann1966procrustes}. Procrustes matches the dimensions of the two networks and, being an isometric embedding for $D_\txt\le D_\img$ (the case for all but three encoder pairs in the paper; Appendix~\ref{sec:op-details}), carries the class names into the visual space with the distances between them preserved. Unlike LFA~\citep{lfa-iccv23}, which estimates it on all $K\cdot C$ image-text pairs, we estimate it on the $C$ prototype pairs. Image features are left unchanged, and every text feature is mapped and renormalized into an \emph{aligned class name},
\begin{equation}
\label{eq:post_OP}
\boldsymbol{y} = \frac{\mathbf{W}^\star \boldsymbol{t}}{\lVert\mathbf{W}^\star \boldsymbol{t}\rVert_2} \in \mathbb{R}^{D_\img}.
\end{equation}
The aligned similarity $\langle\boldsymbol{x},\boldsymbol{y}_c\rangle$ can already serve as a classifier, but an orthogonal map can only match the class means. The class names land far from the images they describe, as Fig.~\ref{fig:teaser}a shows, and at 16 shots the classifier is 6.7 points behind a linear probe (Table~\ref{tab:decomp}). We therefore treat the alignment as the starting point of what follows.

\subsection{Learning a map from images toward their class names}
\label{sec:flow}

After alignment, image features and class names lie on the same unit sphere $S^{D_\img-1}$. From the $K\cdot C$ support pairs we learn a map that pulls each image toward the name of its class:
\begin{equation}
\label{eq:endpoint}
\hat{\boldsymbol{x}}_1(\boldsymbol{x}) = \frac{\boldsymbol{x} + f_\theta(\boldsymbol{x})}{\lVert \boldsymbol{x} + f_\theta(\boldsymbol{x})\rVert_2},
\qquad
\mathcal{L}(\theta)=\mathbb{E}_{(\boldsymbol{x},\boldsymbol{y})\sim\Omega}\left[\,1-\left\langle \hat{\boldsymbol{x}}_1(\boldsymbol{x}),\,\boldsymbol{y}\right\rangle\right],
\end{equation}
where $f_\theta$ is a residual MLP whose output layer is zero-initialized, so that $\hat{\boldsymbol{x}}_1=\boldsymbol{x}$ before training. At that point TAP leaves every query untouched and only moves each class name toward its support mean (Sec.~\ref{sec:inference}), the \emph{identity map} row of the tables. The loss is cosine regression of each support image onto its aligned class name, the simplest objective that suffices. In Sec.~\ref{sec:why-flow} we test alternative objectives, cross-entropy over the aligned class names and flow matching~\citep{lipman2023flowmatching,chen2023riemannianfm}, and find that, applied partially as described next, all reach accuracies within about 1 point of one another.

\subsection{Partial transport along the learned map}
\label{sec:inference}

Applying the map fully degrades accuracy (Sec.~\ref{sec:why-flow}), while not applying it at all reduces the classifier to the aligned class names on their class means. TAP takes an intermediate point along the map, on both sides. Let $\gamma(\boldsymbol{a},\boldsymbol{b};t)$ be the spherical geodesic from $\boldsymbol{a}$ to $\boldsymbol{b}$ at fraction $t\in[0,1]$ (the slerp). For a query $\boldsymbol{x}$ and a transport fraction $\tau\in[0,1]$,
\begin{equation}
\label{eq:ode}
\boldsymbol{z}^{(\tau)}=\gamma\big(\boldsymbol{x},\hat{\boldsymbol{x}}_1(\boldsymbol{x});\tau\big),
\qquad
\boldsymbol{z}_c^{(1-\tau)}=\gamma\big(\boldsymbol{y}_c,\boldsymbol{x}_c;\,1-\tau\big):
\end{equation}
the query travels a fraction $\tau$ toward where the map would send it, and each class name travels the complementary fraction toward its class support mean $\boldsymbol{x}_c$; both moves are closed-form expressions (Fig.~\ref{fig:teaser}b). The transported score is their cosine similarity,
\begin{equation}
\label{eq:logits}
s_c^{\text{TAP}} = \left\langle \boldsymbol{z}^{(\tau)} , \boldsymbol{z}_c^{(1-\tau)} \right\rangle ,
\end{equation}
which, following common practice~\citep{tip-adapter-eccv22,clap-fs-adapt-cvpr24}, is mixed with the closed-form similarity it started from:
\begin{equation}
\label{eq:mix}
s_c = (1-\alpha)\,s_c^{\text{TAP}} + \alpha\,\langle \boldsymbol{x}, \boldsymbol{y}_c \rangle .
\end{equation}
Fig.~\ref{fig:tau} in Sec.~\ref{sec:why-flow} traces accuracy as a function of $\tau$. Partial transport combines two sources of accuracy. The class names, moved toward their class means, retain the accuracy under distribution shift of the closed-form prior, and the query, moved toward the map's output, adds the in-distribution accuracy of a learned classifier; Sec.~\ref{sec:why-flow} separates the two contributions and shows that they hold for every training objective we tested. Partial transport is the feature-space counterpart of interpolating fine-tuned and zero-shot weights~\citep{wortsman2022wiseft}, applied to both the query and the class names.

\paragraph{Determining $\alpha$ and $\tau$ without held-out data.}
Selecting the two scalars on a validation split costs labeled images, the resource few-shot adaptation is short of, so we set both from the support alone. Let $\rho$ be the \emph{alignment cosine}, the mean cosine between each aligned class name and its class support mean, $\rho=\frac1C\sum_c\langle \boldsymbol{y}_c,\boldsymbol{x}_c\rangle$, a by-product of Eq.~\ref{eq:op} that measures how far the alignment alone takes the names toward the images. $\rho$ assumes the class names are correct and cannot detect wrong ones. We set
\begin{equation}
\label{eq:rule}
\alpha=\min\!\left(0.6,\,\tfrac1K\right), \qquad \tau=\rho+(1-\rho)\,\alpha .
\end{equation}
The two scalars respond to different quantities, $\alpha$ to the number of shots and $\tau$ to the quality of the alignment. The prior carries weight $\alpha$ in inverse proportion to the shots, 0.6 at 1 shot and $1/16$ at 16. The cap of 0.6 was fixed a priori. It must be below 1, since at $\alpha=1$ Eq.~\ref{eq:mix} gives the transported score no weight and TAP reduces to the Procrustes-only classifier, and is kept above $1/2$ so that $\alpha$ keeps decreasing with $K$ (Appendix~\ref{sec:cap} varies it). The query travels as far as the alignment already agrees with the images plus a share $\alpha$ of what is left. Hence $\tau$ is largest when $K$ is smallest, which is when the complementary fraction $1-\tau$ that moves each class name toward its class mean should be smallest, since at 1 shot that mean is a single image (Table~\ref{tab:decomp}). As $K$ grows the schedule decays to $\rho$. Every TAP result in the comparison tables is reported under this \emph{closed-form schedule} and, beside it, with $(\alpha,\tau)$ \emph{validated} on the split the baselines use, which shows the effect of selecting the two scalars on validation labels. With wrong class names, validated selection largely recovers the vision-only classifier (Appendix~\ref{subsec:anchor-control}). The same schedule is applied, unchanged, to three further image encoders and five further text encoders (Sec.~\ref{sec:beyond}).

Finally, when a classifier on the same features is at hand, its log posterior and that of TAP (the softmax of Eq.~\ref{eq:mix} at the text encoder's logit scale) can be averaged at equal weight; the two make different errors, and Sec.~\ref{sec:fewshot} shows that this combination is the strongest CLIP-text row from 2 shots on.

\section{Experiments}
\label{sec:experiments}

\paragraph{Setup.}
\label{sec:baselines}
Both encoders are frozen throughout, DINOv3-B/16~\citep{simeoni2025dinov3} for images and the CLIP-B/16 text tower~\citep{clip-icml21} for class names, except in Sec.~\ref{sec:beyond}. We follow the CoOp protocol~\citep{coop-ijcv22} with $K\in\{1,2,4,8,16\}$ support images per class on its eleven datasets (listed in Appendix~\ref{sec:imp_det}), official test splits, 3 seeds and the same support for every method. TAP's map is a two-block residual MLP of width 1536 (11.8M parameters) trained with AdamW at $2\cdot10^{-4}$. Accuracy under distribution shift is measured by adapting on $K$-shot ImageNet and evaluating, unchanged, on ImageNet-V2, -Sketch, -A and -R~\citep{recht2019imagenetv2,wang2019imagenetsketch,hendrycks2021imageneta,hendrycks2021imagenetr}; their mean is the \emph{OOD average}.

Baselines with a hyper-parameter select it on the CoOp validation split of $\min(K,4)$ extra images per class, spending $K+\min(K,4)$ labels, whereas TAP under the schedule spends $K$; TAP is also reported \emph{validated} on that split. The vision-only baselines are cosine centroids, an $\ell_2$-regularized linear probe and GDA~\citep{GDA-CLIP_2024}. The text-anchored baselines are the Procrustes classifier of Sec.~\ref{sec:op}, LFA~\citep{lfa-iccv23} as released (Appendix~\ref{sec:imp_det}), a Tip-Adapter cache~\citep{tip-adapter-eccv22} on the Procrustes score, and a Cross-modal probe~\citep{crossmodal-cvpr23}, which adds each aligned class name to the support as an extra sample. Two further rows are ours: the Prior mixture, a log-linear blend of the probe's and the aligned-text posteriors with weight $\alpha$ from Eq.~\ref{eq:rule}, and TAP with the identity map ($f_\theta\equiv0$).

\subsection{Few-shot classification on eleven datasets}
\label{sec:fewshot}

Table~\ref{tab:by-shot} reports the mean over the eleven datasets of the CoOp benchmark at 1 to 16 shots, in three blocks: vision-only classifiers, baselines that use the class names through the Procrustes alignment, and TAP.

\begin{table}[!ht]
\footnotesize
\renewcommand{\arraystretch}{0.85}
\centering
\caption{\textbf{Few-shot accuracy on eleven datasets by number of shots.} Mean over the 11 CoOp datasets, frozen DINOv3-B features, CLIP-B/16 text, 3 seeds (seed std of the mean at most 1.1). The val.\ column marks rows that select hyper-parameters on a $\min(K,4)$-image validation split and so spend $K+\min(K,4)$ labels. Text rows use the Procrustes-aligned class names. Bold: best per column among CLIP-text rows; the grey row swaps in SigLIP2 text. Further rows, per-dataset results and paired gains: Appendix Tables~\ref{tab:by-shot-ablations}, \ref{tab:d11-detailed-independent} and~\ref{tab:d11-detailed-probe}.}
\label{tab:by-shot}
\setlength{\tabcolsep}{8pt}
\begin{tabular}{l l c | c c c c c}
\toprule
method & text & val. & 1 & 2 & 4 & 8 & 16 \\
\midrule
Linear probe                                & -- & --     & 59.99 & 67.50 & 74.17 & 79.40 & 83.39 \\
Linear probe                                & -- & \cmark & 60.02 & 69.96 & 78.08 & 82.82 & 85.77 \\
GDA                                         & -- & \cmark & 59.69 & 70.24 & 78.10 & 82.55 & 85.17 \\
\midrule
LFA                                         & CLIP & --     & 58.64 & 68.99 & 76.29 & 81.03 & 84.16 \\
Tip-Adapter cache                           & CLIP & \cmark & 63.09 & 70.31 & 76.26 & 79.72 & 82.19 \\
Prior mixture                               & CLIP & \cmark & 63.00 & 70.64 & 78.08 & 82.82 & 85.78 \\
Cross-modal probe                           & CLIP & --     & 61.08 & 68.56 & 74.97 & 79.76 & 83.52 \\
Cross-modal probe                           & CLIP & \cmark & 62.59 & 71.81 & 78.66 & 82.90 & 85.89 \\
\midrule
TAP                                         & CLIP & --     & \textbf{64.73} & 72.79 & 79.27 & 83.14 & 86.09 \\
TAP                                         & CLIP & \cmark & 64.56 & 72.75 & 79.41 & 83.49 & 86.26 \\
TAP $+$ Cross-modal probe                   & CLIP & \cmark & 64.69 & \textbf{72.93} & \textbf{79.68} & \textbf{83.69} & \textbf{86.53} \\
\midrule
\textcolor{gray}{TAP}                       & \textcolor{gray}{SigLIP2} & \textcolor{gray}{--} & \textcolor{gray}{64.94} & \textcolor{gray}{72.80} & \textcolor{gray}{79.33} & \textcolor{gray}{83.31} & \textcolor{gray}{86.14} \\
\bottomrule
\end{tabular}
\end{table}

The Prior mixture row blends the aligned-name score into the validated probe and trains nothing more. It is 3.0 points ahead at 1 shot, 0.7 at 2, and indistinguishable from the probe afterwards. The class text dominates the decision when a single image per class is the only visual evidence, and is outweighed as labeled images accumulate. The learned map extends the range of shot counts over which the prior helps. TAP under the schedule is above the validated probe at every shot count; the standard deviation of the per-seed paired difference is at most 0.6 (0.07 at 4 shots), so the gains through 8 shots are several standard deviations wide, while the one at 16 (0.32) is about one standard deviation, within seed noise. Against the untuned probe, which spends the same $K$ labels, it is ahead by 2.7 to 5.3 points at every shot count. At 1 shot it is also above every text-using baseline while spending fewer labels, and validated $(\alpha,\tau)$ change it by a few tenths of a point. The gain over the validated probe fades with $K$, as expected of a prior, which indicates that TAP uses the class text as one such prior: its contribution is largest when the support carries little information about the class and decreases as the labeled evidence grows. Two ImageNet 1-shot controls confirm that the gain comes from the names and from their alignment. Under the schedule, assigning the names to the wrong classes drops accuracy 7.0 points below the vision-only centroids, and replacing the Procrustes solution by a fixed random semi-orthogonal map costs 13.3 points against TAP. With validated selection, the two gaps shrink to 0.2 and 7.6 points (Appendix Tables~\ref{tab:anchor-control} and~\ref{tab:unimodal_op_ablation}). At 16 shots the class names still contribute, but to accuracy under distribution shift rather than in distribution, as Sec.~\ref{sec:imagenet16} shows. Swapping CLIP's text tower for SigLIP2's (grey row) changes the eleven-dataset mean by at most 0.2 points; its advantage is under shift (Sec.~\ref{sec:imagenet16}).

Per dataset (Appendix Tables~\ref{tab:d11-detailed-independent} and~\ref{tab:d11-detailed-probe}), TAP's gain persists to 16 shots on Cars, SUN397, Food and ImageNet and turns negative on DTD and Aircraft, where the probe is stronger at higher shot counts (Sec.~\ref{sec:conclusion}). Averaging TAP's log posterior with the Cross-modal probe's, two classifiers that make different errors, is the best CLIP-text row of Table~\ref{tab:by-shot} from 2 shots on and level with TAP alone at 1 shot. The combination is also a safe default beyond the low-shot regime, as across all datasets and shot counts it never falls more than 0.54 points below the validated probe (Appendix Table~\ref{tab:d11-detailed-probe}), and like that probe it selects on the validation split.

\subsection{ImageNet and its distribution shifts}
\label{sec:imagenet16}
\label{sec:main-dino}

\begin{figure}[!ht]
    \centering
    \includegraphics{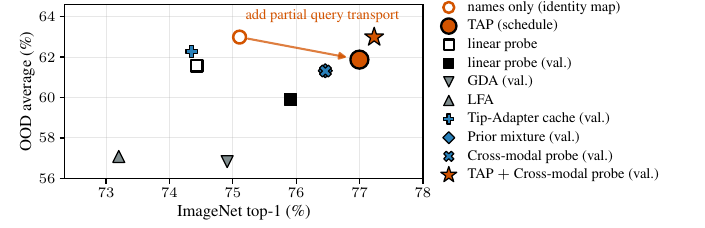}
    \caption{\textbf{In-distribution against out-of-distribution accuracy at 16 shots.} Each method of Table~\ref{tab:main-dino} as a point, 3 seeds, same support; hollow and filled squares are the untuned and validated linear probe. One shot: Appendix Fig.~\ref{fig:frontier-k1}.}
    \label{fig:frontier}
\end{figure}

Table~\ref{tab:main-dino} adapts on $K$-shot ImageNet and evaluates on ImageNet and, unchanged, on its four shifts, at 1, 4 and 16 shots (all shot counts: Appendix Table~\ref{tab:ood-by-shot}), and Fig.~\ref{fig:frontier} plots each method's 16-shot result as a point in the plane of ImageNet accuracy against the OOD average. The two axes separate two properties that a single accuracy conflates: how well a classifier fits the source distribution and how well it transfers under distribution shift. The two linear-probe rows of Table~\ref{tab:main-dino} already show the trade-off: selecting the regularization strength on four validation images per class raises ImageNet accuracy and lowers the OOD average (right and down in Fig.~\ref{fig:frontier}), and GDA and LFA lose even more under shift without gaining in distribution. The rows that use the class names, in contrast, gain under distribution shift, and every one of them except LFA is above the validated probe's OOD average at every shot count.

\begin{table}[!ht]
\footnotesize
\renewcommand{\arraystretch}{0.85}
\centering
\caption{\textbf{ImageNet and its distribution shifts by number of shots.} Frozen DINOv3-B features; left ImageNet top-1, right the average over ImageNet-V2, -Sketch, -A and -R; 3 seeds, rows and ``val.'' as in Table~\ref{tab:by-shot}. Bold: best per column among CLIP-text rows; grey rows swap in SigLIP2 text. Per-shift breakdown: Appendix Table~\ref{tab:main-dino-shifts}.}
\label{tab:main-dino}
\setlength{\tabcolsep}{5pt}
\begin{tabular}{l l c | c c c | c c c}
\toprule
 & & & \multicolumn{3}{c|}{ImageNet} & \multicolumn{3}{c}{OOD average} \\
method & text & val. & 1 & 4 & 16 & 1 & 4 & 16 \\
\midrule
Linear probe                                & -- & --     & 47.42 & 64.40 & 74.43 & 39.97 & 54.39 & 61.58 \\
Linear probe                                & -- & \cmark & 47.45 & 67.57 & 75.91 & 39.98 & 53.90 & 59.90 \\
GDA                                         & -- & \cmark & 47.42 & 67.63 & 74.91 & 40.10 & 51.66 & 56.83 \\
\midrule
LFA                                         & CLIP & --     & 51.40 & 65.94 & 73.20 & 41.09 & 51.65 & 57.08 \\
Tip-Adapter cache                           & CLIP & \cmark & 55.30 & 68.63 & 74.35 & 47.48 & 57.77 & 62.29 \\
Prior mixture                               & CLIP & \cmark & 55.17 & 69.89 & 76.46 & 47.57 & 58.15 & 61.33 \\
Cross-modal probe                           & CLIP & --     & 50.31 & 65.64 & 74.73 & 43.01 & 55.59 & 61.82 \\
Cross-modal probe                           & CLIP & \cmark & 55.95 & 70.74 & 76.46 & 46.65 & 58.06 & 61.31 \\
\midrule
TAP                                         & CLIP & --     & \textbf{57.43} & 70.69 & 77.00 & \textbf{49.35} & 58.01 & 61.88 \\
TAP                                         & CLIP & \cmark & 57.21 & 70.76 & 77.06 & 49.13 & 58.58 & 62.56 \\
TAP $+$ Cross-modal probe                   & CLIP & \cmark & 57.22 & \textbf{70.99} & \textbf{77.23} & 49.08 & \textbf{58.93} & \textbf{62.99} \\
\midrule
\textcolor{gray}{TAP}                       & \textcolor{gray}{SigLIP2} & \textcolor{gray}{--} & \textcolor{gray}{57.66} & \textcolor{gray}{70.85} & \textcolor{gray}{76.94} & \textcolor{gray}{50.87} & \textcolor{gray}{59.31} & \textcolor{gray}{63.21} \\
\textcolor{gray}{TAP $+$ Cross-modal probe} & \textcolor{gray}{SigLIP2} & \textcolor{gray}{\cmark} & \textcolor{gray}{58.54} & \textcolor{gray}{71.76} & \textcolor{gray}{77.40} & \textcolor{gray}{50.95} & \textcolor{gray}{60.26} & \textcolor{gray}{63.60} \\
\bottomrule
\end{tabular}
\end{table}

TAP is above the validated probe on both ImageNet and the OOD average at every shot count, by $+10.0$ / $+9.4$ points at 1 shot and $+1.1$ / $+2.0$ at 16. Its OOD average is above every baseline's at 1 and 2 shots under the schedule, and at every shot count with validated $(\alpha,\tau)$. From 4 shots on, the best text-using baseline is up to 0.4 points ahead of the schedule under shift, the Tip-Adapter cache at 8 and 16 shots, which is 2.1 and 2.6 points behind TAP on ImageNet. At 16 shots TAP and its combination are the only rows above both probe settings on both axes, as Fig.~\ref{fig:frontier} shows. The in-distribution margin decreases with $K$ as on the eleven-dataset mean, while the margin under shift remains 2.0 points at 16 shots. This margin is measured against the validated probe, whose selection of $C$ on in-distribution data lowers its OOD average. Against the untuned probe and the cosine centroids, which select nothing, it is 0.2 to 0.3 points under the schedule and 0.9 to 1.0 with validated $(\alpha,\tau)$. Moving only the class names (Table~\ref{tab:decomp}) reaches an OOD average of 62.99, 1.3 points above the centroids (Appendix Table~\ref{tab:ood-by-shot}), so at 16 shots the class names add accuracy under shift that the 16 labeled images per class do not supply. The gains are largest where the support images are least informative, at 1 shot and away from the source distribution, which is the pattern a text prior should produce and the evidence that TAP uses the class names as such a prior.

Finally, the two greyed-out rows swap CLIP's text tower for SigLIP2's with the same frozen vision model and the same schedule. Every OOD average rises, by 1.3 to 1.5 points for TAP, while TAP on ImageNet changes by at most 0.2, so this choice of text encoder matters mainly under shift. Sec.~\ref{sec:beyond} varies both encoders.

\subsection{Partial versus full transport}
\label{sec:why-flow}

\begin{figure}[!ht]
    \centering
    \includegraphics{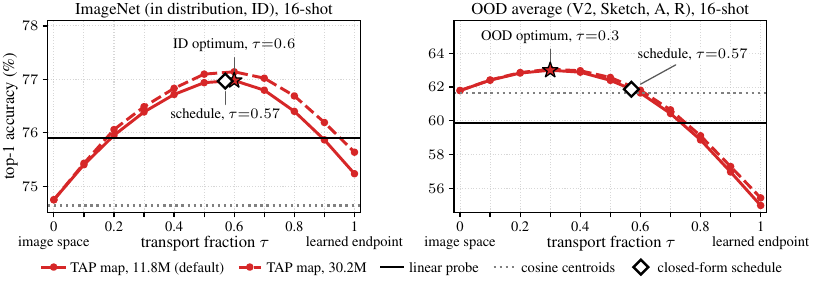}
    \caption{\textbf{Accuracy along the transport fraction $\tau$ on 16-shot ImageNet.} ImageNet top-1 (in distribution, ID) and OOD average for TAP's map at width 1536 (solid, 11.8M parameters) and 2560 (dashed); 3-seed means (seed std at most 0.28 at every $\tau$), $\alpha{=}1/16$. At $\tau{=}0$ the query is untouched and the class names sit on their support means; at $\tau{=}1$ the query is at the learned endpoint and the class names are the raw aligned text. Horizontal lines: the validated linear probe and cosine centroids. Stars mark the test-grid optima, the diamond the schedule's $\tau{=}0.57$, set from the support alone; both curves are above both baselines for $\tau\in[0.20,0.60]$. One shot: Appendix Fig.~\ref{fig:tau-k1}.}
    \label{fig:tau}
\end{figure}

Fig.~\ref{fig:tau} traces accuracy along the transport fraction $\tau$ on 16-shot ImageNet. Both curves rise above the linear probe over a wide interior range, ImageNet accuracy peaking near $\tau=0.6$ and the OOD average near $\tau=0.3$, and both fall below it as $\tau$ approaches one, while the schedule, set from the support alone, lands between the two optima. Doubling the map's width leaves the curves essentially unchanged (Appendix Table~\ref{tab:width}).

\begin{table}[!htb]
\footnotesize
\renewcommand{\arraystretch}{0.85}
\centering
\caption{\textbf{Partial against full transport for four training objectives.} 16-shot ImageNet, ImageNet top-1 / OOD average, 3 seeds ($\pm$: seed std). One residual architecture trained on the same support with each objective and scored twice: \emph{partial transport} is TAP's inference under the schedule ($\tau{=}0.57$, $\alpha{=}1/16$), \emph{full transport} the same network used as an ordinary adapter ($\tau{=}1$, $\alpha{=}0$); $\Delta_{\mathrm{OOD}}$ is their difference on the OOD average. The first row has no learned map. Widths, learning rates and per-shift results: Appendix~\ref{sec:ablations}.}
\label{tab:why-flow}
\setlength{\tabcolsep}{4pt}
\begin{tabular}{l r | c c | c c | c}
\toprule
 & & \multicolumn{2}{c|}{partial transport} & \multicolumn{2}{c|}{full transport} & \\
training objective & params (M) & ImageNet & OOD avg. & ImageNet & OOD avg. & $\Delta_{\mathrm{OOD}}$ \\
\midrule
none (identity map)         & 0    & 75.11 & 62.99\,{\scriptsize$\pm$}\,0.36 & 69.23 & 58.07\,{\scriptsize$\pm$}\,0.22 & $+$4.9 \\
\midrule
cosine regression (TAP)     & 11.8 & 77.00 & 61.88\,{\scriptsize$\pm$}\,0.19 & 74.87 & 54.08\,{\scriptsize$\pm$}\,0.14 & $+$7.8 \\
cross-entropy on names      & 11.8 & 76.29 & 62.94\,{\scriptsize$\pm$}\,0.25 & 73.19 & 56.24\,{\scriptsize$\pm$}\,0.21 & $+$6.7 \\
flow matching, geodesic     & 15.7 & 76.67 & 62.14\,{\scriptsize$\pm$}\,0.18 & 73.82 & 53.27\,{\scriptsize$\pm$}\,0.22 & $+$8.9 \\
flow matching, straight line& 15.7 & 76.19 & 62.08\,{\scriptsize$\pm$}\,0.19 & 70.08 & 49.11\,{\scriptsize$\pm$}\,0.43 & $+$13.0 \\
\midrule
cosine regression           & 30.2 & 77.14 & 62.04\,{\scriptsize$\pm$}\,0.18 & 75.31 & 54.53\,{\scriptsize$\pm$}\,0.23 & $+$7.5 \\
cross-entropy on names      & 30.2 & 76.35 & 62.91\,{\scriptsize$\pm$}\,0.32 & 73.12 & 56.48\,{\scriptsize$\pm$}\,0.17 & $+$6.4 \\
\bottomrule
\end{tabular}
\end{table}

Table~\ref{tab:why-flow} trains the same residual architecture with four objectives: cosine regression, cross-entropy over the aligned class names, and flow matching along geodesics or straight lines. It scores each network twice, at the schedule's $\tau$ (partial transport) and at $\tau=1$ (full transport). Used fully, no objective reaches the validated probe on either axis, and all are far below it under distribution shift. Stopped part-way, every one is above the probe on both, 6 to 13 points above its own endpoint under shift. The four objectives differ by about a point at the schedule's $\tau$ against an 8-point swing along $\tau$ in Fig.~\ref{fig:tau}, and neither training length nor the interpolation path is the cause, as Appendix Tables~\ref{tab:earlystop} and~\ref{tab:interp} show. The transport fraction, not the objective, is the design variable that matters.

\begin{table}[!htb]
\footnotesize
\renewcommand{\arraystretch}{0.85}
\centering
\caption{\textbf{Decomposition of the transport: class-name side, query side, both.} Same checkpoints, schedule's $\alpha$: $\tau_{\mathrm{img}}$ is the fraction the query travels toward the learned endpoint, $\tau_{\mathrm{proto}}$ the fraction each class name travels toward its class mean. ImageNet top-1 / OOD average, 3 seeds.}
\label{tab:decomp}
\setlength{\tabcolsep}{6pt}
\begin{tabular}{l c c | c c | c c}
\toprule
 & & & \multicolumn{2}{c|}{1 shot} & \multicolumn{2}{c}{16 shots} \\
variant & $\tau_{\mathrm{img}}$ & $\tau_{\mathrm{proto}}$ & ImageNet & OOD & ImageNet & OOD \\
\midrule
Procrustes only (aligned names)  & 0      & 0      & 54.92 & 47.12 & 69.23 & 58.07 \\
names only (identity map)        & 0      & $1-\tau$ & 55.51 & 48.14 & 75.11 & 62.99 \\
query only                       & $\tau$ & 0      & 57.69 & 49.21 & 76.53 & 60.70 \\
both (TAP)                       & $\tau$ & $1-\tau$ & 57.43 & 49.35 & 77.00 & 61.88 \\
learned endpoint, same $\alpha$  & 1      & 0      & 57.44 & 48.60 & 75.24 & 54.99 \\
\midrule
\multicolumn{3}{l}{schedule $\tau$ (ImageNet)} & \multicolumn{2}{c|}{0.77} & \multicolumn{2}{c}{0.57} \\
\bottomrule
\end{tabular}
\end{table}

Table~\ref{tab:decomp} switches each side of the transport on alone, on the same checkpoints, at 1 and 16 shots. At 16 shots moving only the names gives the best OOD average in the table and stays below the probe on ImageNet, moving only the query does the reverse, and moving both is best on ImageNet and 1.1 points from the best under shift. This locates the two gains of Sec.~\ref{sec:imagenet16}: at 16 shots the gain under distribution shift comes from the class names, and what the learned map adds is the in-distribution accuracy that takes the prior above the probe. At 1 shot the query side accounts for nearly all of the gain and moving the names adds a fraction of a point. Letting the two fractions vary independently gains at most 0.3 points in distribution, see Appendix Fig.~\ref{fig:tau2d}.

A linear probe on the endpoint features $\hat{\boldsymbol{x}}_1(\boldsymbol{x})$ matches the probe on the original features in distribution at 16 shots but loses 2.6 points under shift (Appendix~\ref{sec:fx}), and scoring these endpoints against unmoved class names, as full transport does, costs a further 3.2 (Tables~\ref{tab:why-flow} and~\ref{tab:fx}). Partial transport acts on both drops, since the query keeps part of its original features and each class name moves toward its class mean, adapting the text prior to the observed images. With a fixed random alignment in place of Procrustes, full transport reaches 54.6 under shift, against 54.1 (Appendix Table~\ref{tab:unimodal_op_ablation}), so the accuracy loss comes from regressing onto the class-name targets, even randomly placed ones, while the alignment matters under partial transport (7.6 points at 1 shot with validated $(\alpha, \tau)$).

\subsection{Other image and text encoders}
\label{sec:beyond}
\label{sec:text-encoders}

Appendix Table~\ref{tab:encoders} repeats the ImageNet protocol at 1 and 16 shots, changing one encoder at a time (top block: image encoder, CLIP text fixed; bottom block: text encoder, DINOv3-B fixed). TAP uses the schedule with each pair's own alignment cosine, and the probe is validated as before.

For every image encoder TAP is above the probe on both axes at both shot counts. For DINOv3-L and DINOv2-L, as for DINOv3-B, the gain is largest at 1 shot and, at 16 shots, larger under shift than in distribution. DINOv3-L gains less than DINOv3-B (7.5 against 10.0 points at 1 shot) and DINOv2-L least, while CAPI-L, trained by masked image modelling alone and with a much weaker probe, gains 5.8 / 5.4 points at 1 shot and, at 16 shots, the most of the four encoders (3.7 / 3.2). For DINOv3-L and DINOv2-L, the schedule is within 0.15 / 0.8 points of validated selection. For CAPI-L, validation adds up to 3.5 / 2.7 points, most at low shot (Appendix Table~\ref{tab:encoders-allk}). CAPI-L's features lie close to one shared direction (the mean cosine between two images is 0.62, against 0.01 for DINOv3-B), so every cosine in that space is high, including the alignment cosine (0.83--0.89), and the schedule sets $\tau$ close to full transport. More generally, the schedule is least accurate where the prior is weak or the alignment cosine is inflated, as for CAPI-L and, at 1 shot, for mini-GTE, where validated selection adds 2.2 / 3.3 points (Appendix Table~\ref{tab:text-encoders-val}) at the cost of the validation labels.

\begin{wrapfigure}{r}{0.45\textwidth}
\vspace{-12pt}
\centering
\includegraphics{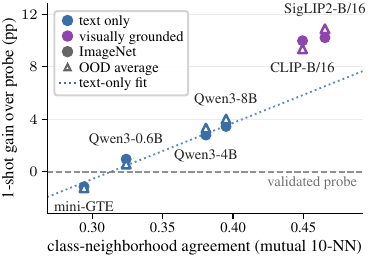}
\vspace{-6pt}
\caption{\textbf{Class neighborhoods and prior strength.} Mutual 10-NN agreement between the class names and the visual class means (DINOv3-B, ImageNet test images, same order from the 1-shot support) against TAP's 1-shot gain over the validated probe under the schedule, 3 seeds. Filled: in distribution, hollow: OOD average. Qwen3 = Qwen3-Embedding. Dotted: least-squares line through the four text-only encoders.}
\label{fig:mknn}
\vspace{-2pt}
\end{wrapfigure}
The strength of the prior depends on the text encoder (Appendix Tables~\ref{tab:encoders} and~\ref{tab:text-encoders-val}). Visually grounded text encoders (SigLIP2 and CLIP), trained jointly with an image encoder, give the largest gains, 9 to 11 points over the probe at 1 shot. Text-only encoders give a weaker prior, which at 1 shot increases with Qwen3-Embedding size, from 1.0 to 2.8 and 3.5 points over the probe for the 0.6B, 4B and 8B models, and from 0.6 to 3.3 and 4.0 under distribution shift. The weakest text-only encoder, mini-GTE, is 1.1 points below the probe under the schedule and 1.1 above it once $(\alpha,\tau)$ are validated. By 16 shots the choice of text encoder matters little, as every encoder improves on the probe, most of all under distribution shift, and all lie within about half a point of one another in distribution. Among text-only encoders, the gain follows how well the class neighborhoods match the visual ones, measured by the mutual 10-NN agreement (Fig.~\ref{fig:mknn}, Appendix~\ref{sec:mknn}), which gives the same order when computed from the 1-shot support alone and falls to chance with the class names shuffled. Visually grounded encoders lie above the trend of the text-only ones.

\paragraph{Cost.}
\label{sec:cost}
TAP's adaptation is a $768{\times}512$ SVD (22\,ms) plus one training run of the map (55\,s) with no hyper-parameter search, against 1.6\,s for the validated probe and 8.7\,s for the validated Cross-modal probe; inference adds 30 MFLOPs per image, 0.08\% of the encoder's FLOPs (Appendix Table~\ref{tab:cost}).

\section{Related work}
\label{sec:related}

\paragraph{Few-shot classifiers on frozen features.}
A simple classifier on a strong frozen embedding is hard to beat~\citep{chen2019closer,tian2020rethinking}, the more so with self-supervised encoders~\citep{oquab2024dinov2,simeoni2025dinov3} and the self-distillation objectives behind them~\citep{caron2021dino,shalam2024unsupervised}, and \citet{GDA-CLIP_2024} make the same observation for CLIP. CLIP adapters keep both towers frozen and modify prompts, caches, features or logits~\citep{coop-ijcv22,Zhu2022PromptalignedGF,tip-adapter-eccv22,susx-iccv23,clip-adapter-iccv21,cafo-cvpr23,clap-fs-adapt-cvpr24,awt-neurips24,graphadapter-neurips23,li2025text}; \citet{crossmodal-cvpr23} treat the class text as an extra training sample of its class, and LP++~\citep{huang2024lpplus} blends a linear probe with CLIP's text logits. All of them need image and text features that are already comparable, which ties them to CLIP's image tower. TAP gives a self-supervised encoder the same text score through the closed-form alignment of Sec.~\ref{sec:op}, and the adapters that carry over are the baselines of Table~\ref{tab:by-shot}.

\paragraph{Aligning encoders that were not trained together.}
Linear maps between separately trained embedding spaces go back to cross-lingual word vectors~\citep{mikolov2013exploiting} and DeViSE~\citep{frome2013devise}. Relative representations, latent-space translation and ASIF~\citep{moschella2023relative,maiorca2023latent,norelli2023asif} connect unimodal encoders through paired examples, Text-to-Concept~\citep{moayeri2023text2concept} maps vision encoders linearly into CLIP space, and alignability grows with scale~\citep{huh2024platonic}. LFA~\citep{lfa-iccv23} is the closest to our alignment step: a Procrustes map on paired image--text features, mainly between CLIP's own two towers and, through a fixed random projection, from self-supervised encoders to CLIP text. Secs.~\ref{sec:op} and~\ref{sec:fewshot} give the two differences, prototype-level estimate and partial use. Projectors trained on millions of captions~\citep{freezealign-cvpr25,merullo2023limber,blip2-icml23} and text towers trained against a locked image encoder~\citep{lit-cvpr22,jose2024dinotxt,barsellotti2025talk2dino} solve a related problem at a data scale that $K$ images per class do not reach~\citep{kumar2022finetuning}.

\paragraph{Interpolating between a learned solution and a prior.}
\citet{kumar2022finetuning} show that fine-tuning distorts pretrained features and can fall below a linear probe out of distribution, and WiSE-FT~\citep{wortsman2022wiseft} repairs this by averaging fine-tuned and zero-shot weights, with the coefficient chosen on held-out data. Partial transport is the counterpart for a frozen encoder, in feature space rather than weight space: the learned solution is the map's endpoint, the prior is the aligned class name, and the operating point is a fraction $\tau$ along the geodesic between them, on both sides, read off the support. Geodesic mixup~\citep{oh2023geodesic} interpolates image and text embeddings on the sphere to augment CLIP fine-tuning. Sec.~\ref{sec:why-flow} asks the same question of adapters on frozen features and finds the same failure at full strength, for cross-entropy as for flow matching~\citep{lipman2023flowmatching,liu2023flowstraight,chen2023riemannianfm,scaling-rectifiedflow-icml24,crossflow-cvpr25,omniflow-cvpr25}.

\section{Conclusion}
\label{sec:conclusion}

Self-supervised vision encoders give stronger frozen few-shot features than the CLIP image tower, but, having no text tower, their adaptation discards the class names. An orthogonal alignment estimated from the support prototypes places the class names of an independently pre-trained text encoder in the visual space, where they act as a prior: the gain over a linear probe is largest at 1 and 2 shots and under distribution shift, and fades as labeled images accumulate. A map trained to carry images toward their class names extends this gain further, provided it is applied only part of the way: the transport fraction, not the training objective, is the design variable that matters, and it can be read off the support. The gain holds across four image encoders, and across six text encoders it is largest with visually grounded ones, grows with the size of text-only ones, and at 1 shot follows how well each text encoder's class neighborhoods match the visual ones. Class names are thus a valuable source of few-shot accuracy for self-supervised encoders, and TAP delivers it with one short training run and no validation labels.

\paragraph{Limitations.} At 1 and 2 shots, published CLIP adapters remain ahead on the eleven-dataset mean (Appendix Table~\ref{tab:d11-averages}); they start from CLIP's zero-shot classifier, which TAP's vision-only encoder lacks, and from 4 shots TAP is ahead of all of them. The 16-shot gain on that mean is within seed noise, as expected once labels suffice, while the gain under distribution shift remains. On DTD and Aircraft, TAP under the schedule is below the validated probe at higher shot counts, and averaging the two nearly closes the gap on DTD and turns it into a gain on Aircraft. Our experiments cover vision transformers and English class names.

\newpage
\subsection*{AI use statement}
In this work, we used generative AI tools for research execution and for writing. An AI coding assistant (Claude, via the Kiro CLI) was used, under the authors' direction, to write and run experiment, evaluation and analysis scripts, to aggregate results into tables and figures, and to draft and edit text; all experimental settings were specified by the authors and all reported numbers were re-derived from the raw run outputs and checked by the authors. Generative AI was not used to design the method, to produce or alter experimental results, or to generate reviews of related work; the ideas, claims and conclusions are the authors' own. We have reviewed all AI-assisted work and take responsibility for the final content of this work, including text, claims and artifacts produced with the aid of AI tools.

\subsection*{Ethics statement}
This work studies few-shot image classification with publicly available pretrained encoders and public benchmark datasets. It does not involve human subjects, private data, or new data collection. Text-anchored classifiers inherit the biases of both the vision and the text encoder they are built from, and because TAP admits vision and text encoders that were never pretrained as a pair, the resulting combination has not been audited by anyone; practitioners should audit it for the deployment domain rather than assume the properties of either encoder alone.

\subsection*{Reproducibility statement}
All encoders are frozen, publicly released checkpoints (Appendix~\ref{sec:imp_det} lists the exact identifiers). Few-shot splits follow the CoOp protocol; the validation split used by the baselines, the hyperparameter grids, and TAP's closed-form schedule for its two inference scalars (Eq.~\ref{eq:rule}) are given in Sec.~\ref{sec:inference} and Appendix~\ref{sec:imp_det}. Per-dataset numbers with standard deviations over three seeds are in Appendix~\ref{subsec:detailed_results}. Code, prompts and the scripts that produce every table and figure will be released.

\bibliography{refs}
\bibliographystyle{iclr2027_conference}

\newpage
\begin{center}{\LARGE\sc Appendix}\end{center}
\vspace{4pt}
\appendix

\section{Implementation details}
\label{sec:imp_det}

\paragraph{Datasets.} The eleven datasets of the CoOp protocol~\citep{coop-ijcv22} are
ImageNet~\citep{deng2009imagenet}, Caltech101~\citep{fei2004learning}, OxfordPets~\citep{parkhi2012cats},
StanfordCars~\citep{krause20133d}, Flowers102~\citep{nilsback2008automated}, Food101~\citep{bossard2014food},
FGVCAircraft~\citep{maji2013fine}, SUN397~\citep{xiao2010sun}, DTD~\citep{cimpoi2014describing},
EuroSAT~\citep{helber2019eurosat} and UCF101~\citep{soomro2012ucf101}. We use CoOp's released test splits and class names, and sample the support and validation images from its training and validation splits with 3 seeds; on SUN397 the training/validation division is our own. The four
distribution shifts of Sec.~\ref{sec:main-dino} are ImageNet-V2~\citep{recht2019imagenetv2},
ImageNet-Sketch~\citep{wang2019imagenetsketch}, ImageNet-A~\citep{hendrycks2021imageneta} and
ImageNet-R~\citep{hendrycks2021imagenetr}, evaluated with the class names of the ImageNet classes each of them covers.

\paragraph{Encoders and prompts.} Vision, all frozen, CLS token unless stated: DINOv3-B/16 (\texttt{facebook/dinov3-vitb16-pretrain-lvd1689m}), DINOv3-L/16 (\texttt{facebook/dinov3-vitl16-pretrain-lvd1689m}) and DINOv3-S/16~\citep{simeoni2025dinov3}; DINOv2-L/14 (\texttt{facebook/dinov2-large})~\citep{oquab2024dinov2}; CAPI-L/14 (\texttt{capi\_vitl14\_lvd} from \texttt{facebookresearch/capi} via torch.hub, its 1024-d global representation)~\citep{capi2025}; the CLIP image towers of Table~\ref{tab:encoder-scaling} from open\_clip (\texttt{openai} weights). At test time images are resized to 256 and center-cropped to 224, except for the CLIP image towers, which use CLIP's own preprocessing (resized and center-cropped to 224); training uses random-resized crops of scale $[0.5,1]$ with horizontal flips. Text, all frozen: CLIP-B/16 and CLIP-L/14 text towers (open\_clip, \texttt{openai})~\citep{clip-icml21}, loaded with the QuickGELU activation the OpenAI weights were trained with (\texttt{force\_quick\_gelu=True}; by default, open\_clip's \texttt{ViT-B-16} configuration builds a standard GELU without an error and gives weaker class-name features), SigLIP2-B/16 text tower (\texttt{ViT-B-16-SigLIP2}, \texttt{webli}, open\_clip)~\citep{tschannen2025siglip2}, Qwen3-Embedding-0.6B, -4B and -8B (\texttt{Qwen/Qwen3-Embedding-0.6B}, \texttt{-4B}, \texttt{-8B})~\citep{qwen3} and mini-GTE (\texttt{prdev/mini-gte})~\citep{li2023gte} from Hugging Face, mean-pooled. Prompts: on ImageNet the class prototype is the mean of CLIP's seven selected ImageNet templates; on the ten other datasets it is the CoOp dataset-specific template (``a photo of a \{class\}, a type of pet.'' and so on)~\citep{coop-ijcv22}. The same prototypes feed every text-using method.

\paragraph{TAP's learned map.} The residual map $f_\theta$ is the residual MLP of \citet{RCG2023} without its time conditioning: 2 blocks of width 1536 with \texttt{SiLU} activations, input and output width equal to the encoder dimension, and a zero-initialized output layer, so that $\hat{\boldsymbol{x}}_1(\boldsymbol{x})=\boldsymbol{x}$ before training (Sec.~\ref{sec:flow}). It has 11.8M parameters at $D_\img=768$. It is trained on the $KC$ support pairs by cosine regression onto the aligned class names (Eq.~\ref{eq:endpoint}) with AdamW at lr $=2\mathrm{e}{-4}$, for 200 epochs on all datasets except ImageNet, which uses 50 epochs, with batch size 32 for $K\le4$ and 128 for $K\ge8$; the flow-matching rows of Table~\ref{tab:why-flow} keep the lr $=5\mathrm{e}{-5}$ at which they were tuned. The frozen encoder is run once on 32 augmented views of each support image, and every epoch uses one of these views per image, drawn at random; the class means and the Procrustes fit use the unaugmented image. AdamW uses weight decay $10^{-3}$, and the learning rate follows a cosine decay to zero. Encoders are frozen; the OP map is estimated in closed form on the $K$-shot support and kept fixed while the map is trained. Nothing is learned on the text side: the class names move along the closed-form geodesic of Eq.~\ref{eq:ode}. $\alpha$ and $\tau$ follow Eq.~\ref{eq:rule}: $\alpha=\min(0.6,1/K)$ and $\tau=\rho+(1-\rho)\alpha$, with $\rho$ the alignment cosine, the mean cosine between the OP-aligned class names and the normalized support class means, computed once per task from the support; no held-out images are used. The validated rows reported throughout use a grid search ($\alpha\in\{0,0.1,\dots,1\}$, $\tau\in\{0,0.2,0.3,0.4,0.5,0.6,0.8,1\}$) on the validation split of $\min(K,4)$ images per class. The objective controls of Table~\ref{tab:why-flow} share this architecture at widths 1536 and 2560 (11.8M and 30.2M); the flow rows add time conditioning and train at learning rate $5\cdot10^{-5}$ against $2\cdot10^{-4}$ for the MLPs, and swapping the two learning rates changes no ordering. All other hyperparameters are fixed across datasets and shot counts.

\paragraph{Matched baselines (Sec.~\ref{sec:baselines}).} All baselines and controls use the same frozen features and the same $K$-shot support. Baselines with a hyperparameter select it on a validation split of $\min(K,4)$ labeled images per class, disjoint from the support (the CoOp split; on ImageNet, whose CoOp split is the test set, we draw it from the training set); TAP under the closed-form schedule does not use this split (Eq.~\ref{eq:rule}). \textit{Cosine centroids:} class means of $\ell_2$-normalized support features, prediction by cosine similarity. \textit{Linear probe:} multinomial logistic regression on $\ell_2$-normalized features, $\ell_2$ penalty $C$ selected on the validation split from $\{10^{-2},10^{-1},\dots,10^{3}\}$ (log-spaced, 6 values); features are the frozen, $\ell_2$-normalized support features. \textit{Linear probe (fixed):} the same with $C{=}1$ and no selection. We use $C{=}1$, the unselected default, rather than a value such as $C{=}10$ that happens to work well on these features: any other fixed choice would itself be a selection made on test accuracy. The untuned probe is sensitive to it at high shot, $C{=}10$ reaching 85.63 against $C{=}1$'s 83.39 on the eleven-dataset mean at sixteen shots (Table~\ref{tab:d11-averages}), and insensitive at low shot (60.11 against 59.99 at one shot). Every comparison in the main text is made against the \emph{validated} probe, which does not depend on this choice. \textit{GDA:} class means and a shared within-class covariance $\Sigma$ estimated from the support, shrunk toward the isotropic matrix, $(1-\lambda)\Sigma+\lambda\,\mathrm{tr}(\Sigma)/D\cdot I$, with $\lambda\in\{0.05,0.1,0.2,0.5,0.8,0.95\}$ selected on the validation split; prediction by the Gaussian discriminant $\boldsymbol{x}^\top\Sigma^{-1}\boldsymbol{\mu}_c-\tfrac12\boldsymbol{\mu}_c^\top\Sigma^{-1}\boldsymbol{\mu}_c$; at one shot there is no within-class covariance and we set $\Sigma=I$, which is the cosine-centroid classifier. \textit{Prior mixture (ours, Sec.~\ref{sec:baselines}):} the log-softmax of the probe's logits (with $C$ already selected as above) mixed with the log-softmax of $s\,\langle\boldsymbol{x},\boldsymbol{y}_c\rangle$, where $\boldsymbol{y}_c$ are the OP-aligned prototypes (closed form from the same support) and $s$ is the frozen text encoder's pretrained logit scale ($\exp$ of CLIP's \texttt{logit\_scale}: 100 for CLIP-B/16), not a tuned or learned quantity; $\alpha$ is $\min(0.6,1/K)$ as for TAP (Eq.~\ref{eq:rule}). The control therefore trains nothing and uses no held-out data beyond the probe's $C$. TAP's own loss is the cosine regression of Eq.~\ref{eq:endpoint} only; no cross-entropy or contrastive term is used. \textit{Tip-Adapter cache~\citep{tip-adapter-eccv22}:} keys are the $KC$ normalized support features, values their one-hot labels; the logit is the aligned text score $s\,\langle\boldsymbol{x},\boldsymbol{y}_c\rangle$ plus $\alpha_t$ times the affinity $\exp(-\beta(1-\cos))$ summed over the cache, with $(\alpha_t,\beta)\in\{0.1,0.3,0.5,1,2,4,8,16,32,64\}\times\{1,2,3,4,5.5,7,10\}$ selected on the validation split; nothing is fine-tuned. \textit{Cross-modal probe~\citep{crossmodal-cvpr23}:} the linear probe above trained on the $KC$ support features plus the $C$ aligned class names as one extra sample per class with sample weight $w$; the untuned row uses $w{=}1$, $C{=}1$, the validated row selects $(w,C)\in\{1,2,4,8,16\}\times\{0.01,0.03,0.1,0.3,1,3,10,30,100\}$ on the validation split. \textit{LFA~\citep{lfa-iccv23}:} the released code (\texttt{feature\_alignment.py}) applied to our features. LFA's own procedure for uni-modal encoders of unequal dimension is a fixed Gaussian random projection of the image features to the text dimension before alignment (its \texttt{gaussian\_projection} step, used for its BYOL, Barlow Twins and MoCo v3 experiments); we follow it ($768\to512$). LFA then fits a closed-form Procrustes map on all $KC$ one-to-one image--text pairs (\texttt{get\_one\_to\_one\_features}) and refines it for 200 steps of its re-ranking loss (AdamW, lr $5\cdot10^{-4}$, $\beta$ chosen by its own cross-validation); prediction is the cosine between the mapped query and the raw names. Both steps are LFA's, and they, not the prototype-level fit, separate LFA from our Procrustes-only row at one shot (51.40 against 54.92 on ImageNet).

\paragraph{Compute.} Experiments were run on single NVIDIA A100 and L40S GPUs; the timings of Table~\ref{tab:cost} are on an L40S. Metrics are top-1 accuracy, reported as the mean over 3 seeds; seeds change the support/validation sample and the initialization of the learned map.

\section{Computational cost and scalability}
\label{subsec:computational_cost}

Table~\ref{tab:cost} reports the measured adaptation and inference costs of every method of Table~\ref{tab:main-dino} on one L40S, all of them after the test features have been encoded once (Sec.~\ref{sec:cost}). The paragraphs below read those numbers as functions of the number of classes $C$ and the number of shots $K$.

\begin{table}[t]
\centering
\footnotesize
\caption{\textbf{Cost after feature caching}, ImageNet 16-shot, DINOv3-B features, 1000 classes, one NVIDIA L40S; median of repeated timings after a warm-up. FLOPs count multiplications and additions separately (2 per multiply-add); Table~\ref{tab:encoder-scaling} lists multiply-adds. Adaptation: one fit, and as validated in Table~\ref{tab:main-dino} (the probe's $C$ grid, Tip-Adapter's $(\alpha_t,\beta)$ grid, the cross-modal probe's $(w,C)$ grid; TAP's validated $(\alpha,\tau)$ grid adds 0.09\,s). Methods that use class text share a one-off 1.9\,s pass of the 1000 names through the CLIP text tower, counted in the TAP rows and not in the other text rows. Inference: cost per image on top of the shared encoder forward (batch 256); the encoder itself is given for reference. Memory: parameters and cached tensors of the head.}
\label{tab:cost}
\setlength{\tabcolsep}{5pt}
\begin{tabular}{l r r | r r | r}
\toprule
 & \multicolumn{2}{c|}{adaptation (s)} & \multicolumn{2}{c|}{inference, per image} & memory \\
method & one fit & validated & $\mu$s & MFLOPs & MB \\
\midrule
Linear probe                & 0.12 & 1.6 & 0.16 & 1.5 & 2.9 \\
GDA                         & 0.003 & -- & 0.16 & 1.5 & 2.9 \\
Tip-Adapter cache           & 0 & 0.06 & 2.5 & 58 & 50 \\
LFA                         & 3.0 & -- & 0.6 & 2.3 & 3.0 \\
Cross-modal probe           & 0.10 & 8.7 & 0.17 & 1.5 & 2.9 \\
\midrule
TAP                         & 57 & 57 & 9.2 & 30 & 51 \\
TAP $+$ cross-modal probe   & 57 & 66 & 10.1 & 31 & 54 \\
\midrule
\textit{DINOv3-B forward (reference)} & & & \textit{730} & \textit{35\,864} & \\
\bottomrule
\end{tabular}
\end{table}

\paragraph{Adaptation.} Of TAP's 57 s, 55 s are the training of the residual map; the closed-form part is one text forward pass over the $C$ class names (1.9 s) and the SVD of Eq.~\ref{eq:op} (22 ms). Both scale with $C$ alone: $C$ short prompts to encode, one thin SVD of a $D_\txt\times D_\img$ matrix, and $C$ class means to average. Together they are of the same order as fitting a linear probe with validation (1.6 s), which is why the rows that need nothing learned, the Procrustes-only classifier, the prior mixture and centroids with the aligned score, are as cheap to adapt as the cheapest baseline and are the whole of TAP at $\tau{=}0$. Training the map is what separates TAP from those fractions of a second: its cost is linear in the number of support features and in the number of epochs, and it is unaffected by the closed-form schedule. Selecting $(\alpha,\tau)$ on validation instead adds one scoring pass over the validation features per grid point, on top of the same training.

\paragraph{Inference.} The head costs 9.2\,$\mu$s and 30 MFLOPs per image, that is 0.08\% of the FLOPs and 1.3\% of the latency of the DINOv3-B forward pass that produced the feature. The two residual blocks account for almost all of it: the two geodesics and the product with the $C$ transported names are the cost of a cosine classifier, so the per-image cost is flat in $K$ and grows with $C$ only in the final $C\times D_\img$ product, as for a linear probe. In FLOPs this is about 20 times a probe (1.5 MFLOPs) and about half a Tip-Adapter cache (58 MFLOPs), whose cost, unlike TAP's, grows with $KC$ because every support feature is kept at test time; in wall-clock the cache is faster (2.5 against 9.2\,$\mu$s), being one large matrix product. The transported class names are computed once per task, not per query.

\paragraph{Memory and parameters.} 51 MB holds the map, the OP matrix and the $C$ transported names, against 2.9 MB for a probe and 50 MB for the 16-shot Tip-Adapter cache. The 11.8M trainable parameters are the map alone; nothing in the encoders is updated, and no encoder forward pass is repeated during adaptation. A narrower map lowers both memory and adaptation time at a small cost in accuracy (Table~\ref{tab:width}), and the linear residual map of Sec.~\ref{sec:why-flow} has about twenty times fewer parameters (0.6M).

\section{Algorithms} \label{sec:algorithms}

\begin{algorithm}[H]
\caption{TAP adaptation}
\label{alg:train}
\begin{algorithmic}[1]
\REQUIRE support set $\Omega=(\{\boldsymbol{s}_i\}_{i=1}^N,\{\boldsymbol{l}_i\}_{i=1}^N)$ of $N=KC$ images, $K$ per class
\REQUIRE frozen encoders $f_{\img}, f_{\txt}$
\REQUIRE residual map $f_\theta$ with a zero-initialized output layer
\STATE \textbf{compute} image and class-name embeddings
$\{\boldsymbol{x}_i\}_{i=1}^N$ and $\{\boldsymbol{t}_i\}_{i=1}^N$
(Eq. \ref{eq.x_and_y})
\STATE \textbf{average} the support features of each class and normalize, giving the prototypes $\{\boldsymbol{x}_c\}_{c\in C}$
\STATE \textbf{estimate} the OP map $W^\star$ from the $C$ prototype pairs by SVD (Eq.~\ref{eq:op}, Sec.~\ref{sec:op})
\STATE \textbf{align} the class names to the visual space:
$\boldsymbol{y}_i \gets W^\star \boldsymbol{t}_i / \lVert W^\star \boldsymbol{t}_i\rVert$ for $i=1,\ldots,N$ (Eq.~\ref{eq:post_OP})
\STATE \textbf{compute} the alignment cosine
$\rho \gets \tfrac{1}{C}\sum_{c\in C}\langle \boldsymbol{y}_c,\boldsymbol{x}_c\rangle$
\FOR{minibatches $(\boldsymbol{x},\boldsymbol{y})$ of support pairs}
    \STATE \textbf{compute} the endpoint
    $\hat{\boldsymbol{x}}_1(\boldsymbol{x}) = (\boldsymbol{x}+f_\theta(\boldsymbol{x}))/\lVert\boldsymbol{x}+f_\theta(\boldsymbol{x})\rVert$
    \STATE \textbf{update} $\theta$ by cosine regression onto the aligned class name,
    $1-\langle\hat{\boldsymbol{x}}_1(\boldsymbol{x}),\boldsymbol{y}\rangle$ (Eq. \ref{eq:endpoint})
\ENDFOR
\STATE \textbf{set} $\alpha\gets\min(0.6,1/K)$, $\tau\gets\rho+(1-\rho)\alpha$ (Eq.~\ref{eq:rule}; no held-out data)
\end{algorithmic}
\end{algorithm}

\vspace{-12pt}

\begin{algorithm}[H]
\caption{Few-shot inference: partial transport}
\label{alg:infer}
\begin{algorithmic}[1]
\REQUIRE
query $s$;
class labels $\{l_c\}_{c\in C}$;
encoders $f_{\img}, f_{\txt}$;
residual map $f_\theta$;
map $W^\star$;
class prototypes $\{\boldsymbol{x}_c\}_{c\in C}$;
params $\tau$, $\alpha$;
\STATE \textbf{compute} embeddings
$\boldsymbol{x}$ and $\{\boldsymbol{t}_c\}_{c\in C}$
(Eq. \ref{eq.x_and_y})
\STATE \textbf{align} the class names to the visual space:
$\boldsymbol{y}_c \gets W^\star \boldsymbol{t}_c / \lVert W^\star \boldsymbol{t}_c\rVert$ for every $c\in C$
\STATE \textbf{compute} the endpoint $\hat{\boldsymbol{x}}_1(\boldsymbol{x})$ of the learned map (Eq. \ref{eq:endpoint})
\STATE \textbf{transport} the query a fraction $\tau$ along the geodesic toward it,
$\boldsymbol{z}^{(\tau)}\gets\gamma(\boldsymbol{x},\hat{\boldsymbol{x}}_1(\boldsymbol{x});\tau)$ (Eq. \ref{eq:ode})
\STATE \textbf{transport} every class name the complementary fraction toward its class prototype,
$\boldsymbol{z}_c^{(1-\tau)}\gets\gamma(\boldsymbol{y}_c,\boldsymbol{x}_c;1-\tau)$, in closed form (Eq. \ref{eq:ode})
\STATE \textbf{compute} the transported score $\langle\boldsymbol{z}^{(\tau)},\boldsymbol{z}_c^{(1-\tau)}\rangle$ and mix it with $\langle\boldsymbol{x},\boldsymbol{y}_c\rangle$ by $\alpha$, giving $s_c$ (Eq. \ref{eq:mix})
\STATE \textbf{predict} class $c=\arg\max_{c\in C} s_c$
\end{algorithmic}
\end{algorithm}

\section{Ablations}\label{sec:ablations}

\begin{table}[h]
\footnotesize
\centering
\caption{\textbf{Closed-form baselines and TAP by number of shots} (complements Table~\ref{tab:by-shot}). Left: 11-dataset mean. Middle and right: ImageNet and its OOD average after $K$-shot adaptation on ImageNet. All rows use the same frozen DINOv3-B features, CLIP-B/16 text and support sets; 3 seeds. Closed-form rows use $\alpha=\min(0.6,1/K)$ and the schedule $\tau$; the identity-map row is TAP with the learned map removed (aligned names moved a fraction $1-\tau$ toward the class support means, query unchanged); the cache row is Tip-Adapter's key-value cache on DINOv3-B features with validated $(\alpha,\beta)$. The two TAP rows repeat Tables~\ref{tab:by-shot} and~\ref{tab:main-dino}; the two combination rows average validated TAP's log posterior with the validated probe's and with the validated cross-modal probe's at equal weight. Which combination is better depends on the axis: on the eleven-dataset mean the cross-modal probe wins at 1, 2 and 4 shots, by up to 0.37, and the plain probe at 8 and 16, by at most 0.10; on ImageNet and under shift the cross-modal probe wins at every shot count. Per-shift columns at sixteen shots: Table~\ref{tab:main-dino-shifts}.}
\label{tab:by-shot-ablations}
\setlength{\tabcolsep}{3.2pt}
\resizebox{\linewidth}{!}{%
\begin{tabular}{l | c c c c c | c c c c c | c c c c c}
\toprule
 & \multicolumn{5}{c|}{11 datasets (mean)} & \multicolumn{5}{c|}{ImageNet} & \multicolumn{5}{c}{ImageNet OOD average} \\
method & 1 & 2 & 4 & 8 & 16 & 1 & 2 & 4 & 8 & 16 & 1 & 2 & 4 & 8 & 16 \\
\midrule
Cosine centroids                   & 59.69 & 68.52 & 75.60 & 79.55 & 81.96 & 47.42 & 58.56 & 66.99 & 71.98 & 74.64 & 40.10 & 48.95 & 55.42 & 59.56 & 61.64 \\
Linear probe (validated)           & 60.02 & 69.96 & 78.08 & 82.82 & 85.77 & 47.45 & 59.05 & 67.57 & 72.63 & 75.91 & 39.98 & 48.33 & 53.90 & 57.82 & 59.90 \\
Centroids $+$ Procrustes score     & 61.90 & 69.81 & 76.05 & 79.70 & 82.05 & 52.37 & 61.53 & 67.90 & 72.28 & 74.75 & 45.61 & 52.34 & 56.60 & 59.98 & 61.79 \\
TAP, identity map                  & 63.09 & 70.32 & 76.36 & 79.64 & 81.72 & 55.51 & 63.70 & 69.62 & 73.19 & 75.11 & 48.14 & 54.25 & 58.54 & 61.46 & 62.99 \\
Tip-Adapter cache                  & 63.09 & 70.31 & 76.26 & 79.72 & 82.19 & 55.30 & 63.17 & 68.63 & 72.22 & 74.35 & 47.48 & 53.71 & 57.77 & 60.72 & 62.29 \\
Prior mixture                      & 63.00 & 70.64 & 78.08 & 82.82 & 85.78 & 55.17 & 63.34 & 69.89 & 73.82 & 76.46 & 47.57 & 53.78 & 58.15 & 60.41 & 61.33 \\
\midrule
TAP (schedule)                     & 64.73 & 72.79 & 79.27 & 83.14 & 86.09 & 57.43 & 65.34 & 70.69 & 74.30 & 77.00 & 49.35 & 54.48 & 58.01 & 60.62 & 61.88 \\
TAP (validated)                    & 64.56 & 72.75 & 79.41 & 83.49 & 86.26 & 57.21 & 65.22 & 70.76 & 74.42 & 77.06 & 49.13 & 54.71 & 58.58 & 61.14 & 62.56 \\
TAP (validated) $+$ probe          & 64.33 & 72.79 & 79.63 & 83.79 & 86.57 & 56.38 & 64.93 & 70.71 & 74.53 & 77.22 & 48.93 & 54.72 & 58.62 & 61.26 & 62.94 \\
TAP (validated) $+$ cross-modal probe & 64.69 & 72.93 & 79.68 & 83.69 & 86.53 & 57.22 & 65.50 & 70.99 & 74.63 & 77.23 & 49.08 & 55.09 & 58.93 & 61.45 & 62.99 \\
\bottomrule
\end{tabular}}
\end{table}

\begin{figure}[h]
\centering
\includegraphics{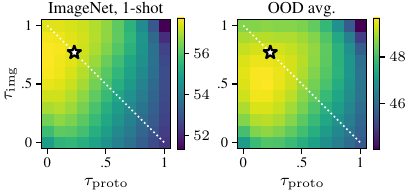}\hfill
\includegraphics{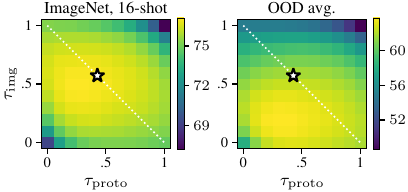}
\caption{\textbf{Independent transport fractions (test-grid oracle, analysis only).} ImageNet (left of each pair) and OOD average (right) over an $11\times11$ grid of $\tau_{\mathrm{img}}$ (query toward its endpoint) and $\tau_{\mathrm{proto}}$ (class name toward its class mean) with the schedule's $\alpha$, 3 seeds, for 1 shot (left pair) and 16 shots (right pair). The star is TAP's coupled schedule $(\tau,1-\tau)$, the dotted line the coupling $\tau_{\mathrm{proto}}=1-\tau_{\mathrm{img}}$. Grid optima, selected on the test set and therefore not a method result: 1 shot, ImageNet 57.72 / 49.35 at $(0.7,0.0)$ and OOD 49.66 at $(0.5,0.2)$ (TAP: 57.43 / 49.35); 16 shots, ImageNet 77.09 / 62.41 at $(0.5,0.3)$ and OOD 63.69 at $(0.2,0.3)$ (TAP: 77.00 / 61.88). In-distribution accuracy is governed by $\tau_{\mathrm{img}}$ (plateau at 0.4--0.7 for 16 shots, 0.5--1.0 for 1 shot); OOD accuracy falls once $\tau_{\mathrm{img}}$ exceeds about 0.3 (16 shots) or 0.7 (1 shot); $\tau_{\mathrm{proto}}$ has a broad optimum at 0.2--0.5 for 16 shots and at 0--0.3 for 1 shot, where the class mean is a single image, and hurts beyond it. One coupled scalar lands within 0.1--0.3 of the two-dimensional optimum in distribution.}
\label{fig:tau2d}
\end{figure}

\begin{table}[h]
\scriptsize
\centering
\caption{\textbf{Class text against the strongest classifiers on the same frozen DINOv3-B features, per shift.} 16-shot ImageNet and the four shifts, evaluated without further adaptation; 3-seed means $\pm$ seed std. The labels column counts the labels each method spends per class: 20 marks the methods that select a hyper-parameter (probe $C$, GDA shrinkage, cache scalars, cross-modal weight, TAP's $(\alpha,\tau)$ when validated) on the $\min(K,4)$-image split, 16 the methods that select nothing. Text-anchored rows use CLIP-B/16 text except the last two. Eleven-dataset means and other shot counts: Tables~\ref{tab:by-shot-ablations} and~\ref{tab:ood-by-shot}.}
\vspace{-2pt}
\label{tab:main-dino-shifts}
\setlength{\tabcolsep}{3pt}
\resizebox{\linewidth}{!}{%
\begin{tabular}{l c c c c c c c}
\toprule
method & labels & ImageNet & V2 & Sk & A & R & OOD avg. \\
\midrule
\rowcolor{gray!12}
\multicolumn{8}{l}{\textit{\textbf{vision-only classifiers}}} \\
Cosine centroids                           & 16 & $74.64 \pm 0.22$ & $65.35 \pm 0.13$ & $53.86 \pm 0.12$ & $51.71 \pm 0.86$ & $75.64 \pm 0.42$ & $61.64 \pm 0.27$ \\
Linear probe                               & 20 & $75.91 \pm 0.28$ & $66.65 \pm 0.25$ & $51.82 \pm 0.19$ & $48.78 \pm 0.81$ & $72.34 \pm 0.60$ & $59.90 \pm 0.12$ \\
GDA~\citep{GDA-CLIP_2024}                  & 20 & $74.91 \pm 0.17$ & $65.36 \pm 0.31$ & $50.74 \pm 0.28$ & $44.88 \pm 1.36$ & $66.35 \pm 1.28$ & $56.83 \pm 0.62$ \\
\midrule
\rowcolor{gray!12}
\multicolumn{8}{l}{\textit{\textbf{class text, prior work}}} \\
Procrustes only                            & 16 & $69.23 \pm 0.14$ & $61.28 \pm 0.22$ & $49.38 \pm 0.32$ & $49.49 \pm 0.41$ & $72.12 \pm 0.14$ & $58.07 \pm 0.22$ \\
LFA~\citep{lfa-iccv23}                     & 16 & $73.20 \pm 0.07$ & $64.32 \pm 0.11$ & $48.49 \pm 0.29$ & $46.78 \pm 0.62$ & $68.75 \pm 0.28$ & $57.08 \pm 0.14$ \\
Tip-Adapter cache~\citep{tip-adapter-eccv22} & 20 & $74.35 \pm 0.26$ & $65.92 \pm 0.29$ & $54.27 \pm 0.37$ & $53.04 \pm 1.17$ & $75.91 \pm 0.81$ & $62.29 \pm 0.65$ \\
Cross-modal probe~\citep{crossmodal-cvpr23} & 16 & $74.73 \pm 0.25$ & $65.72 \pm 0.18$ & $54.15 \pm 0.21$ & $51.68 \pm 0.82$ & $75.71 \pm 0.43$ & $61.82 \pm 0.28$ \\
Cross-modal probe~\citep{crossmodal-cvpr23} & 20 & $76.46 \pm 0.32$ & $67.41 \pm 0.18$ & $53.28 \pm 0.79$ & $50.20 \pm 0.36$ & $74.34 \pm 1.16$ & $61.31 \pm 0.59$ \\
\midrule
\rowcolor{gray!12}
\multicolumn{8}{l}{\textit{\textbf{class text, nothing learned (ours)}}} \\
Centroids $+$ Procrustes score             & 16 & $74.75 \pm 0.17$ & $65.50 \pm 0.20$ & $53.99 \pm 0.14$ & $51.88 \pm 0.91$ & $75.80 \pm 0.42$ & $61.79 \pm 0.25$ \\
TAP, identity map                          & 16 & $75.11 \pm 0.18$ & $66.51 \pm 0.18$ & $55.18 \pm 0.31$ & $53.24 \pm 0.76$ & $77.04 \pm 0.36$ & $62.99 \pm 0.36$ \\
Prior mixture                              & 20 & $76.46 \pm 0.26$ & $67.38 \pm 0.27$ & $53.40 \pm 0.18$ & $50.36 \pm 0.52$ & $74.16 \pm 0.71$ & $61.33 \pm 0.19$ \\
\midrule
\rowcolor{gray!12}
\multicolumn{8}{l}{\textit{\textbf{class text, learned map (ours)}}} \\
TAP, schedule                              & 16 & $77.00 \pm 0.19$ & $68.10 \pm 0.24$ & $54.12 \pm 0.05$ & $52.27 \pm 0.97$ & $73.01 \pm 0.15$ & $61.88 \pm 0.19$ \\
TAP, validated                             & 20 & $77.06 \pm 0.19$ & $68.30 \pm 0.21$ & $54.74 \pm 0.23$ & $53.07 \pm 0.87$ & $74.15 \pm 0.67$ & $62.56 \pm 0.40$ \\
TAP (val.) $+$ probe (val.)                & 20 & $77.22 \pm 0.24$ & $68.53 \pm 0.17$ & $54.97 \pm 0.10$ & $53.36 \pm 0.46$ & $74.90 \pm 0.33$ & $62.94 \pm 0.12$ \\
TAP (val.) $+$ cross-modal probe (val.)    & 20 & $77.23 \pm 0.25$ & $68.61 \pm 0.02$ & $54.97 \pm 0.07$ & $53.37 \pm 0.55$ & $74.99 \pm 0.30$ & $62.99 \pm 0.18$ \\
TAP, full transport ($\tau{=}1,\alpha{=}0$) & 16 & $74.87 \pm 0.14$ & $65.78 \pm 0.08$ & $48.38 \pm 0.12$ & $43.00 \pm 0.79$ & $59.17 \pm 0.37$ & $54.08 \pm 0.14$ \\
\midrule
\rowcolor{gray!12}
\multicolumn{8}{l}{\textit{\textbf{other text encoders, TAP under the schedule (ours)}}} \\
TAP, SigLIP2-B/16 text                     & 16 & $76.94 \pm 0.15$ & $68.10 \pm 0.20$ & $54.92 \pm 0.05$ & $53.70 \pm 0.55$ & $76.11 \pm 0.30$ & $63.21 \pm 0.17$ \\
TAP, mini-GTE text                         & 16 & $76.47 \pm 0.20$ & $67.47 \pm 0.33$ & $53.50 \pm 0.10$ & $51.81 \pm 0.72$ & $73.51 \pm 0.07$ & $61.57 \pm 0.17$ \\
\bottomrule
\end{tabular}}
\end{table}
\vspace{-6pt}

\begin{figure}[t]
    \centering
    \includegraphics[width=\linewidth]{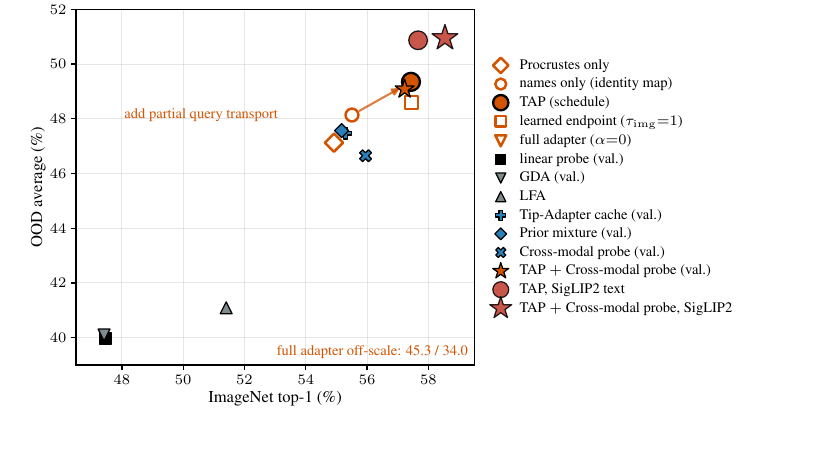}
    \caption{\textbf{ImageNet against its shifts at one shot}, the counterpart of Fig.~\ref{fig:frontier}. Same axes and markers, with the Procrustes-aligned names alone and the two SigLIP2-text rows added. Nothing trades off here: the text-using methods improve both axes, the fully used map excepted, and TAP is at the corner among the CLIP-text rows. The learned map used fully is off the scale at 45.3 / 34.0. The probe and GDA coincide at 47.4 / 40.0.}
    \label{fig:frontier-k1}
\end{figure}

\subsection{Distribution-shift performance as a function of shot count}
\label{subsec:ood-by-shot}

Table~\ref{tab:ood-by-shot} tests how the text prior changes with label availability on ImageNet. The margin of TAP under the schedule over the validated probe falls from $+9.98$ in distribution and $+9.37$ under shift at one shot to $+1.09$ and $+1.98$ at sixteen: a larger fraction of the one-shot gain remains under shift. Which text-anchored row is best moves with $K$. TAP under the schedule is the best row on both axes at one shot; from two shots on the cross-modal combination is the best row in distribution, and under shift it leads at two and four shots and ties with the identity map at eight and sixteen. At sixteen shots the identity map is $0.80$ \emph{below} the probe in distribution while reaching $62.99$ under shift, level with the cross-modal combination and ahead of TAP itself: the split described in Sec.~\ref{sec:imagenet16}, where the learned map buys in-distribution accuracy and the transported names buy accuracy under shift. The prior mixture, which blends the probe's score with the aligned-text score at a single global weight instead of transporting, stays $2.26$ and $1.78$ points behind TAP at one shot and $0.54$ and $0.55$ at sixteen, and is level with it under shift at four ($58.15$ against $58.01$). The two vision-only rows separate for the same reason in reverse: GDA's within-class covariance is worth $+0.27$ over cosine centroids in distribution at sixteen shots and costs $4.81$ under shift, and at one shot, with no covariance to estimate, the two classifiers coincide. Whether the names have to be the correct ones, rather than any well-conditioned set of class-specific targets, is tested separately in Appendix~\ref{subsec:anchor-control}.

\begin{table}[h!]
\captionsetup{width=0.92\linewidth}
\footnotesize
\centering
\caption{\textbf{ImageNet and its shifts by shot count.} Source ImageNet top-1 and OOD avg., the mean over ImageNet-V2, -Sketch, -A and -R; frozen DINOv3-B features, CLIP-B/16 text, 3-seed means, bold best per column (both rows where two agree within 0.01). The per-shift columns at sixteen shots are Table~\ref{tab:main-dino-shifts}. GDA and cosine centroids coincide at one shot, where a single image per class leaves no within-class covariance to estimate.}
\label{tab:ood-by-shot}
\setlength{\tabcolsep}{3pt}
\resizebox{\linewidth}{!}{%
\begin{tabular}{l c c c c c c c c c c}
\toprule
 & \multicolumn{2}{c}{1-shot} & \multicolumn{2}{c}{2-shot} & \multicolumn{2}{c}{4-shot} & \multicolumn{2}{c}{8-shot} & \multicolumn{2}{c}{16-shot} \\
\cmidrule(lr){2-3}\cmidrule(lr){4-5}\cmidrule(lr){6-7}\cmidrule(lr){8-9}\cmidrule(lr){10-11}
method & source & OOD & source & OOD & source & OOD & source & OOD & source & OOD \\
\midrule
Cosine centroids                     & 47.42 & 40.10 & 58.56 & 48.95 & 66.99 & 55.42 & 71.98 & 59.56 & 74.64 & 61.64 \\
Linear probe (validated)             & 47.45 & 39.98 & 59.05 & 48.33 & 67.57 & 53.90 & 72.63 & 57.82 & 75.91 & 59.90 \\
GDA                                  & 47.42 & 40.10 & 58.97 & 46.52 & 67.63 & 51.66 & 72.43 & 55.04 & 74.91 & 56.83 \\
Procrustes only                      & 54.92 & 47.12 & 61.57 & 52.20 & 65.72 & 55.45 & 68.15 & 57.31 & 69.23 & 58.07 \\
Centroids $+$ Procrustes score       & 52.37 & 45.61 & 61.53 & 52.34 & 67.90 & 56.60 & 72.28 & 59.98 & 74.75 & 61.79 \\
Prior mixture (ours)                 & 55.17 & 47.57 & 63.34 & 53.78 & 69.89 & 58.15 & 73.82 & 60.41 & 76.46 & 61.33 \\
TAP, identity map (ours)             & 55.51 & 48.14 & 63.70 & 54.25 & 69.62 & 58.54 & 73.19 & \textbf{61.46} & 75.11 & \textbf{62.99} \\
TAP, schedule (ours)                 & \textbf{57.43} & \textbf{49.35} & 65.34 & 54.48 & 70.69 & 58.01 & 74.30 & 60.62 & 77.00 & 61.88 \\
TAP, validated (ours)                & 57.21 & 49.13 & 65.22 & 54.71 & 70.76 & 58.58 & 74.42 & 61.14 & 77.06 & 62.56 \\
TAP (val.) $+$ probe (val.) (ours)   & 56.38 & 48.93 & 64.93 & 54.72 & 70.71 & 58.62 & 74.53 & 61.26 & 77.22 & 62.94 \\
TAP (val.) $+$ cross-modal probe (val.) (ours) & 57.22 & 49.08 & \textbf{65.50} & \textbf{55.09} & \textbf{70.99} & \textbf{58.93} & \textbf{74.63} & \textbf{61.45} & \textbf{77.23} & \textbf{62.99} \\
\midrule
$\Delta$ TAP (schedule) $-$ probe    & $+9.98$ & $+9.37$ & $+6.29$ & $+6.15$ & $+3.12$ & $+4.11$ & $+1.67$ & $+2.80$ & $+1.09$ & $+1.98$ \\
\bottomrule
\end{tabular}}
\end{table}

\subsection{Control: class names assigned to the wrong classes}
\label{subsec:anchor-control}

Section~\ref{sec:text-encoders} shows that the gain holds for every text encoder at 16 shots, with a strength that depends on the encoder. It does not separate names that describe their class from any well-conditioned set of class-specific targets. This control keeps everything about the text prototypes identical (encoder, prompts, norms, pairwise distances) and breaks only the correspondence between classes and names. We draw one fixed derangement $\pi$ of the 1000 ImageNet classes, so that no class keeps its own name, and train TAP with the embedding of class $\pi(c)$ as the target of class $c$; the Procrustes step, the learned map, the training recipe and both selections of $(\alpha,\tau)$ are unchanged. The experiment is run at one shot, where the prior contributes most (Table~\ref{tab:ood-by-shot}), with three training seeds and the same permutation, under the recipe of Sec.~\ref{sec:baselines}, so the correct-name rows are the paper's own (Table~\ref{tab:main-dino}).

\begin{table}[h]
\centering
\small
\caption{\textbf{TAP with the class names assigned to the wrong classes.} ImageNet 1-shot, DINOv3-B image and CLIP-B/16 text, 3 seeds; standard deviations for ImageNet and the OOD average. ``Shuffled'' rows use the same text prototypes assigned to the wrong classes by one fixed derangement; everything else, including the recipe and both selections of $(\alpha,\tau)$, is the paper's. The val.\ column and the vision-only references are as in Table~\ref{tab:ood-by-shot}.}
\label{tab:anchor-control}
\setlength{\tabcolsep}{3.5pt}
\begin{tabular}{l c c cccc c}
\toprule
method & val. & ImageNet & -V2 & -Sketch & -A & -R & OOD avg \\
\midrule
Cosine centroids (vision-only)          & --     & 47.42 $\pm$ 0.69 & 41.64 & 32.05 & 33.65 & 53.05 & 40.10 $\pm$ 0.95 \\
Linear probe (vision-only)              & \cmark & 47.45 $\pm$ 0.67 & 41.65 & 32.02 & 33.33 & 52.93 & 39.98 $\pm$ 1.05 \\
\midrule
Procrustes only, correct names          & --     & 54.92 & 48.95 & 36.98 & 40.79 & 61.77 & 47.12 \\
TAP, shuffled names                     & --     & 40.45 $\pm$ 0.80 & 34.57 & 24.85 & 21.20 & 36.96 & 29.39 $\pm$ 0.62 \\
TAP, shuffled names                     & \cmark & 47.22 $\pm$ 0.75 & 41.45 & 31.88 & 33.34 & 52.83 & 39.87 $\pm$ 1.09 \\
\textbf{TAP, correct names}             & --     & \textbf{57.43} $\pm$ 0.15 & 50.86 & \textbf{40.21} & \textbf{42.21} & \textbf{64.11} & \textbf{49.35} $\pm$ 0.29 \\
\textbf{TAP, correct names}             & \cmark & 57.21 $\pm$ 0.62 & \textbf{50.97} & 39.59 & 42.04 & 63.93 & 49.13 $\pm$ 0.36 \\
\bottomrule
\end{tabular}
\end{table}

A wrong prior is worse than no prior. Under the schedule the shuffled model reaches 40.45 in distribution and 29.39 under shift, $7.0$ and $10.7$ points below cosine centroids on the same support and $17.0$ and $20.0$ below TAP with the correct names; used at full strength it falls to 22.34 / 11.80, against 45.27 / 33.98 for the correct-name endpoint. The text prototypes therefore help through their correspondence with the classes, not by supplying a well-separated set of class-specific targets, and the ten points TAP gains at one shot are not an artifact of regressing onto separated unit vectors.

The two selections of $(\alpha,\tau)$ behave differently here. The schedule (Eq.~\ref{eq:rule}) reads the support only, and the permutation is nearly invisible there: $\rho$ falls from $0.42$ to $0.36$, so the schedule still gives the aligned score weight $\alpha{=}0.6$ and still transports the query $\tau{=}0.74$ of the way toward a wrong name, which accounts for the $17.0$-point loss. Validated selection detects the permutation: it selects $\tau{=}0$ in two of three seeds, which leaves each name on its class support mean, and recovers the centroid classifier to within $0.20$ in distribution and $0.22$ under shift ($47.22$ / $39.87$). The mutual 10-NN agreement of Sec.~\ref{sec:text-encoders} (Appendix~\ref{sec:mknn}), which needs only the support and no alignment, does register the permutation: for CLIP text it falls from 0.45 to 0.01, the chance level, and from 0.23 to 0.01 when computed from the 1-shot support. We do not use it in the schedule; a label-free check of the class names is left to future work. With an uninformative prior the best operating point of Eq.~\ref{eq:logits} is the vision-only classifier, and one validation image per class, the budget at one shot, suffices to find it. This is a second reason for reporting every TAP number both under the schedule and validated.

\subsection{Sensitivity to the cap on $\alpha$}
\label{sec:cap}
The schedule caps the prior weight at 1 shot at 0.6 (Eq.~\ref{eq:rule}). Table~\ref{tab:cap} replaces the cap by $c\in\{0.4,\dots,0.9\}$, with $\alpha=c$ and $\tau=\rho+(1-\rho)c$, on 1-shot ImageNet. Accuracy is flat between 0.5 and 0.8, within 0.9 points of the best value on both axes, and falls off at 0.9. At $c=1$, Eq.~\ref{eq:mix} gives the transported score no weight and TAP is the Procrustes-only classifier, which needs no checkpoint: 54.92 / 47.12 (Table~\ref{tab:decomp}), 2.5 points in distribution and 2.2 under shift below the schedule's 57.43 / 49.35 in the same table. The default stays at the value fixed a priori. On the eleven datasets, validated selection, which may choose any $\alpha$, picks a mean of 0.60 at 1 shot (15 of 33 dataset-seed pairs in $[0.4,0.7]$, $\alpha=1$ in one). All columns use the checkpoints of Table~\ref{tab:decomp}, whose TAP row is $c=0.6$.
\begin{table}[h]
\centering
\footnotesize
\caption{\textbf{Cap on the prior weight at 1 shot.} 1-shot ImageNet / OOD average, DINOv3-B and CLIP-B/16 text, mean over 3 seeds; $\alpha=c$, $\tau=\rho+(1-\rho)c$. $c=0.6$ is the schedule; $c=1$ is the Procrustes-only classifier of Table~\ref{tab:decomp}.}
\label{tab:cap}
\setlength{\tabcolsep}{6pt}
\begin{tabular}{l c c c c c c}
\toprule
cap $c$ & 0.4 & 0.5 & \textbf{0.6} & 0.7 & 0.8 & 0.9 \\
\midrule
ImageNet & 55.89 & 56.77 & \textbf{57.43} & 57.61 & 57.37 & 56.45 \\
OOD avg & 48.18 & 48.82 & \textbf{49.35} & 49.63 & 49.43 & 48.65 \\
\bottomrule
\end{tabular}
\end{table}

\subsection{What the learned map keeps}
\label{sec:fx}
Sec.~\ref{sec:why-flow} shows that applying the learned map in full loses accuracy under distribution shift. To see what the map removes, we train the linear probe of the baseline, with its protocol ($C$ selected on the $\min(K,4)$-per-class validation split from the same grid), on the endpoint features $\hat{\boldsymbol{x}}_1(\boldsymbol{x})$ of the support instead of the original features $\boldsymbol{x}$, and evaluate it on ImageNet and the four shifts (Table~\ref{tab:fx}). The probe on $\boldsymbol{x}$ is the validated probe of Table~\ref{tab:main-dino}. At 16 shots the endpoint keeps the in-distribution accuracy and loses 2.6 points under shift. At 1 shot it improves on both axes, consistent with the map also carrying the prior of the class names.
\begin{table}[h]
\centering
\footnotesize
\caption{\textbf{What the learned map keeps.} Linear probe on the original features $\boldsymbol{x}$ and on the endpoint features $\hat{\boldsymbol{x}}_1(\boldsymbol{x})$, ImageNet / OOD average, DINOv3-B and CLIP-B/16 text, 3 seeds; $\Delta$ paired over seeds, mean $\pm$ std.}
\label{tab:fx}
\setlength{\tabcolsep}{5pt}
\begin{tabular}{l c c c}
\toprule
& probe on $\boldsymbol{x}$ & probe on $\hat{\boldsymbol{x}}_1(\boldsymbol{x})$ & $\Delta$ \\
\midrule
1 shot & 47.45 / 39.98 & 53.24 / 44.59 & $+5.78\pm0.75$ / $+4.60\pm1.29$ \\
16 shots & 75.91 / 59.90 & 75.76 / 57.31 & $-0.16\pm0.17$ / $-2.58\pm0.05$ \\
\bottomrule
\end{tabular}
\end{table}

\subsection{Class-neighborhood agreement}
\label{sec:mknn}
For a text encoder with template-averaged class-name embeddings $\boldsymbol{t}_c$ and the DINOv3-B class means $\bar{\boldsymbol{x}}_c$, let $\mathcal{N}_T(c)$ and $\mathcal{N}_V(c)$ be the $k=10$ classes nearest to $c$ by cosine similarity in each space. The mutual 10-NN agreement is $\frac{1}{Ck}\sum_c|\mathcal{N}_T(c)\cap\mathcal{N}_V(c)|$, the share of nearest-class relations the two spaces have in common~\citep{huh2024platonic}. It needs no alignment, compares only rankings within each space, and equals $k/(C-1)=0.01$ for unrelated spaces on ImageNet ($C=1000$). Table~\ref{tab:mknn} gives it with the class means of the ImageNet test images (Fig.~\ref{fig:mknn}), of the 16-shot and the 1-shot support (mean over 3 seeds), and with the class names shuffled by the derangement of Appendix~\ref{subsec:anchor-control}. The order of the encoders is the same in the three versions.
\begin{table}[h]
\centering
\footnotesize
\caption{\textbf{Mutual 10-NN agreement} between the class names and the DINOv3-B class means, ImageNet. Chance level 0.01. From the 1-shot support, the shuffled CLIP-text names give 0.012.}
\label{tab:mknn}
\setlength{\tabcolsep}{5pt}
\begin{tabular}{l c c c c}
\toprule
text encoder & test means & 16-shot support & 1-shot support & shuffled names (test means) \\
\midrule
mini-GTE & 0.294 & 0.285 & 0.153 & 0.010 \\
Qwen3-Embedding-0.6B & 0.324 & 0.314 & 0.169 & 0.011 \\
Qwen3-Embedding-4B & 0.381 & 0.368 & 0.195 & 0.010 \\
Qwen3-Embedding-8B & 0.395 & 0.382 & 0.203 & 0.009 \\
CLIP-B/16 & 0.449 & 0.443 & 0.227 & 0.011 \\
SigLIP2-B/16 & 0.465 & 0.456 & 0.233 & 0.011 \\
\bottomrule
\end{tabular}
\end{table}

\subsection{Control: a random map in place of the alignment}
\label{subsec:op_ablation}

This control asks whether the closed-form alignment is needed, since the learned map could in principle discover the correspondence between images and names by itself. On the default pair the text space (512-d) is smaller than the image space (768-d), so the control replaces $\mathbf{W}^\star$ by a fixed random semi-orthogonal $768\times512$ map, the same for every seed, and changes nothing else: same recipe (Sec.~\ref{sec:baselines}), same closed-form schedule and same validated selection. The two arms of Table~\ref{tab:unimodal_op_ablation} are therefore matched, and the Procrustes arm is the paper's own result.

\begin{table}[H]
\centering
\scriptsize
\caption{\textbf{TAP with the Procrustes alignment replaced by a fixed random semi-orthogonal map.} Rows with $\tau{=}1$: full transport, $\alpha=0$. DINOv3-B image and CLIP-B/16 text on ImageNet, 3 seeds, ImageNet top-1 (left) and OOD average (right). The val.\ column is as in Table~\ref{tab:ood-by-shot}; $\Delta$ is the paired difference between the two validated arms. With the random map the alignment cosine is $\rho{=}0.001$ at every shot count, against 0.42 to 0.54 with Procrustes.}
\label{tab:unimodal_op_ablation}
\setlength{\tabcolsep}{3.4pt}
\begin{tabular}{l c | ccccc | ccccc}
\toprule
 & & \multicolumn{5}{c|}{ImageNet} & \multicolumn{5}{c}{OOD average} \\
method & val. & 1 & 2 & 4 & 8 & 16 & 1 & 2 & 4 & 8 & 16 \\
\midrule
Linear probe (vision-only)      & \cmark & 47.45 & 59.05 & 67.57 & 72.63 & 75.91 & 39.98 & 48.33 & 53.90 & 57.82 & 59.90 \\
\midrule
TAP, fixed random map           & --     & 44.14 & 58.51 & 67.29 & 72.08 & 74.65 & 33.87 & 46.61 & 55.56 & 59.57 & 61.66 \\
TAP, fixed random map           & \cmark & 49.61 & 60.34 & 68.62 & 73.13 & 76.28 & 41.11 & 47.10 & 55.21 & 58.56 & 60.54 \\
\textbf{TAP}, Procrustes        & --     & 57.43 & 65.34 & 70.69 & 74.30 & 77.00 & 49.35 & 54.48 & 58.01 & 60.62 & 61.88 \\
\textbf{TAP}, Procrustes        & \cmark & \textbf{57.21} & \textbf{65.22} & \textbf{70.76} & \textbf{74.42} & \textbf{77.06} & \textbf{49.13} & \textbf{54.71} & \textbf{58.58} & \textbf{61.14} & \textbf{62.56} \\
\midrule
TAP, fixed random map, $\tau{=}1$ & -- & 46.59 & 58.33 & 66.79 & 70.98 & 75.14 & 34.81 & 42.27 & 48.95 & 51.44 & 54.59 \\
TAP, Procrustes, $\tau{=}1$ & -- & 45.27 & 57.26 & 66.16 & 70.23 & 74.87 & 33.98 & 41.09 & 48.09 & 50.47 & 54.08 \\
\textit{$\Delta$ (validated)}   &        & $+7.60$ & $+4.88$ & $+2.14$ & $+1.29$ & $+0.77$ & $+8.02$ & $+7.61$ & $+3.38$ & $+2.58$ & $+2.03$ \\
\bottomrule
\end{tabular}
\end{table}

Without the alignment there is no prior, only a classifier. Under the random map the aligned similarity $\langle\boldsymbol{x},\boldsymbol{y}_c\rangle$ is noise ($\rho{=}0.001$), and validated selection responds by setting $\alpha$ to $0$ in eight of the fifteen splits and to $0.1$ in four more, whereas with Procrustes $\alpha$ is never $0$ and is $0.1$ once. What remains is a residual map that regresses images onto a thousand fixed arbitrary unit targets, that is, a classifier with a random code per class. At sixteen shots this classifier is adequate, $76.28$ against the validated probe's $75.91$, but it has no prior, so its gap to TAP follows the label budget as the prior does throughout the paper: $7.60$ in distribution and $8.02$ under shift at one shot, $0.77$ and $2.03$ at sixteen.

Under the schedule the cost is larger at every shot count, $2.22$ to $13.29$ points in distribution, for a mechanical reason: $\tau=\rho+(1-\rho)\alpha$ reduces to $\alpha$ when $\rho$ vanishes, so the query barely moves while each name travels $1-\alpha$ of the way to its class mean, and Eq.~\ref{eq:logits} reduces to the centroid classifier plus a share $\alpha$ of noise. Unlike the wrong names of Appendix~\ref{subsec:anchor-control}, a missing alignment is visible on the support, and both selections respond to it. The alignment is therefore not a shortcut that spares the map some work. It supplies the correspondence that makes the text score a prior rather than an arbitrary label code, and the learned map refines that correspondence instead of discovering it.

\subsection{Encoder scaling}
\label{subsec:encoder-scaling}
Table~\ref{tab:encoder-scaling} is the starting point that the rest of the paper builds on: at comparable vision-backbone compute, linear probes on DINOv3 features are above linear probes on CLIP features at every evaluated scale, and at ViT-B the DINOv3-B probe is 7.8 points above the CLIP-B/16 probe on ImageNet and 11.3 points above on the OOD average. This is the motivation of Sec.~\ref{sec:intro}: the stronger few-shot representation in this comparison is not the CLIP image tower. What TAP adds on top of these features, per image encoder and shot count, is Table~\ref{tab:encoders-allk}; the choice of text encoder with the image encoder fixed is Table~\ref{tab:text-encoders}, bottom block. All rows follow the protocol of Table~\ref{tab:main-dino}: adaptation on 16-shot ImageNet, the probe's $C$ selected on the validation split, evaluation without further adaptation on the four shifts, 3-seed means.

\paragraph{TAP on DINOv3-L, DINOv2-L and CAPI-L at every shot count.}
Table~\ref{tab:encoders-allk} extends Table~\ref{tab:encoders} to $K\in\{1,2,4,8,16\}$ and adds the Procrustes-only classifier (aligned names, no learned map). The schedule's $(\alpha,\tau)$ follow Eq.~\ref{eq:rule} from each encoder's own alignment cosine. The validation split for these encoders is built in the encoder's own feature space with the same image selection as for DINOv3-B ($\min(K,4)$ images per class, disjoint from the support).

\begin{table}[t]
\centering
\scriptsize
\caption{\textbf{The prior is a property of the pair of encoders.} ImageNet / OOD average, 3 seeds; validated probe against TAP under the closed-form schedule, $\Delta$ paired over seeds. Top: one frozen image encoder per row with CLIP-B/16 text, self-supervised distillation~\citep{simeoni2025dinov3,oquab2024dinov2} or masked image modelling alone~\citep{capi2025}. Bottom: one frozen text encoder per row on DINOv3-B features, two trained against images and four on text alone. All shot counts and validated $(\alpha,\tau)$ for the image encoders: Appendix Table~\ref{tab:encoders-allk}; validated results for the text encoders: Appendix Table~\ref{tab:text-encoders-val}.}
\label{tab:encoders}
\label{tab:text-encoders}
\setlength{\tabcolsep}{3.5pt}
\resizebox{\linewidth}{!}{%
\begin{tabular}{l c c c | c c c}
\toprule
 & \multicolumn{3}{c|}{1 shot} & \multicolumn{3}{c}{16 shots} \\
encoder & probe & TAP & $\Delta$ & probe & TAP & $\Delta$ \\
\midrule
\multicolumn{7}{l}{\emph{image encoder}, CLIP-B/16 text} \\
DINOv3-B/16 (default) & 47.45 / 39.98 & 57.43 / 49.35 & $+10.0$ / $+9.4$   & 75.91 / 59.90 & 77.00 / 61.88 & $+1.1$ / $+2.0$ \\
DINOv3-L/16           & 59.99 / 59.28 & 67.47 / 66.38 & $+7.5$ / $+7.1$   & 81.41 / 74.68 & 82.15 / 75.93 & $+0.7$ / $+1.2$ \\
DINOv2-L/14           & 60.13 / 57.36 & 64.24 / 60.54 & $+4.1$ / $+3.2$   & 78.87 / 68.50 & 79.21 / 69.25 & $+0.3$ / $+0.7$ \\
CAPI-L/14 (masked im.)& 33.96 / 20.96 & 39.76 / 26.38 & $+5.8$ / $+5.4$   & 67.40 / 41.83 & 71.15 / 45.00 & $+3.7$ / $+3.2$ \\
\midrule
\multicolumn{7}{l}{\emph{text encoder}, DINOv3-B/16 features (the probe uses no text)} \\
SigLIP2-B/16 (im.--text)  & 47.45 / 39.98 & 57.66 / 50.87 & $+10.2$ / $+10.9$ & 75.91 / 59.90 & 76.94 / 63.21 & $+1.0$ / $+3.3$ \\
CLIP-B/16 (im.--text)     & 47.45 / 39.98 & 57.43 / 49.35 & $+10.0$ / $+9.4$   & 75.91 / 59.90 & 77.00 / 61.88 & $+1.1$ / $+2.0$ \\
Qwen3-Embedding-0.6B      & 47.45 / 39.98 & 48.44 / 40.59 & $+1.0$ / $+0.6$   & 75.91 / 59.90 & 76.51 / 61.56 & $+0.6$ / $+1.7$ \\
Qwen3-Embedding-4B & 47.45 / 39.98 & 50.24 / 43.30 & $+2.8$ / $+3.3$ & 75.91 / 59.90 & 76.86 / 61.95 & $+1.0$ / $+2.1$ \\
Qwen3-Embedding-8B & 47.45 / 39.98 & 50.90 / 43.99 & $+3.5$ / $+4.0$ & 75.91 / 59.90 & 76.88 / 61.85 & $+1.0$ / $+2.0$ \\
mini-GTE                  & 47.45 / 39.98 & 46.31 / 38.76 & $-1.1$ / $-1.2$   & 75.91 / 59.90 & 76.47 / 61.57 & $+0.6$ / $+1.7$ \\
\bottomrule
\end{tabular}}
\end{table}

\begin{table}[h]
\centering
\footnotesize
\caption{\textbf{TAP on DINOv3-L/16, DINOv2-L/14 and CAPI-L/14 at every shot count}, ImageNet / OOD average, CLIP-B/16 text, 3 seeds. $\Delta$ is the paired gain over the linear probe on the same features; the probe selects its $C$ on the validation split (val.\,\cmark), the Procrustes-only classifier and TAP under the schedule use none (val.\,--). Recipe of Table~\ref{tab:main-dino}.}
\label{tab:encoders-allk}
\setlength{\tabcolsep}{4pt}
\resizebox{\linewidth}{!}{%
\begin{tabular}{l c | c c | c c | c c}
\toprule
encoder & $K$ & probe (val.\,\cmark) & Procrustes only (val.\,--) & TAP (val.\,--) & $\Delta$ & TAP (val.\,\cmark) & $\Delta$ \\
\midrule
DINOv3-L & 1  & 59.99 / 59.28 & 65.46 / 63.63 & 67.47 / 66.38 & $+7.5$ / $+7.1$ & 67.61 / 66.23 & $+7.6$ / $+6.9$ \\
         & 2  & 69.51 / 66.80 & 71.16 / 67.86 & 73.88 / 70.74 & $+4.4$ / $+3.9$ & 73.92 / 70.86 & $+4.4$ / $+4.1$ \\
         & 4  & 76.16 / 71.28 & 74.54 / 70.52 & 78.02 / 73.60 & $+1.9$ / $+2.3$ & 78.15 / 73.66 & $+2.0$ / $+2.4$ \\
         & 8  & 79.62 / 73.88 & 76.17 / 71.72 & 80.44 / 75.01 & $+0.8$ / $+1.1$ & 80.51 / 75.40 & $+0.9$ / $+1.5$ \\
         & 16 & 81.41 / 74.68 & 77.11 / 72.32 & 82.15 / 75.93 & $+0.7$ / $+1.2$ & 82.16 / 76.14 & $+0.8$ / $+1.5$ \\
\midrule
CAPI-L   & 1  & 33.96 / 20.96 & 34.14 / 22.87 & 39.76 / 26.38 & $+5.8$ / $+5.4$ & 42.49 / 28.01 & $+8.5$ / $+7.1$ \\
         & 2  & 44.35 / 27.63 & 39.76 / 25.86 & 50.71 / 32.53 & $+6.4$ / $+4.9$ & 54.18 / 35.27 & $+9.8$ / $+7.6$ \\
         & 4  & 54.30 / 33.62 & 44.06 / 28.33 & 61.57 / 39.11 & $+7.3$ / $+5.5$ & 62.83 / 40.22 & $+8.5$ / $+6.6$ \\
         & 8  & 61.93 / 38.54 & 46.66 / 29.76 & 65.95 / 41.81 & $+4.0$ / $+3.3$ & 67.03 / 43.02 & $+5.1$ / $+4.5$ \\
         & 16 & 67.40 / 41.83 & 48.24 / 30.48 & 71.15 / 45.00 & $+3.7$ / $+3.2$ & 71.42 / 45.46 & $+4.0$ / $+3.6$ \\
\midrule
DINOv2-L & 1  & 60.13 / 57.36 & 63.17 / 60.23 & 64.24 / 60.54 & $+4.1$ / $+3.2$ & 64.11 / 60.00 & $+4.0$ / $+2.6$ \\
         & 2  & 68.16 / 62.72 & 68.78 / 64.33 & 70.54 / 64.46 & $+2.4$ / $+1.7$ & 70.47 / 64.84 & $+2.3$ / $+2.1$ \\
         & 4  & 73.74 / 65.70 & 72.37 / 66.86 & 74.93 / 67.06 & $+1.2$ / $+1.4$ & 74.98 / 67.68 & $+1.2$ / $+2.0$ \\
         & 8  & 76.76 / 67.53 & 73.90 / 68.04 & 77.39 / 68.39 & $+0.6$ / $+0.9$ & 77.44 / 68.75 & $+0.7$ / $+1.2$ \\
         & 16 & 78.87 / 68.50 & 74.60 / 68.50 & 79.21 / 69.25 & $+0.3$ / $+0.7$ & 79.32 / 68.47 & $+0.4$ / $0.0$ \\
\midrule
DINOv3-B & 1  & 47.45 / 39.98 & 54.92 / 47.12 & 57.43 / 49.35 & $+10.0$ / $+9.4$ & 57.21 / 49.13 & $+9.8$ / $+9.2$ \\
         & 2  & 59.06 / 48.33 & 61.57 / 52.20 & 65.34 / 54.48 & $+6.3$ / $+6.1$ & 65.22 / 54.71 & $+6.2$ / $+6.4$ \\
         & 4  & 67.57 / 53.90 & 65.72 / 55.45 & 70.69 / 58.01 & $+3.1$ / $+4.1$ & 70.76 / 58.58 & $+3.2$ / $+4.7$ \\
         & 8  & 72.63 / 57.82 & 68.15 / 57.31 & 74.30 / 60.62 & $+1.7$ / $+2.8$ & 74.42 / 61.14 & $+1.8$ / $+3.3$ \\
         & 16 & 75.91 / 59.90 & 69.23 / 58.07 & 77.00 / 61.88 & $+1.1$ / $+2.0$ & 77.06 / 62.56 & $+1.1$ / $+2.7$ \\
\bottomrule
\end{tabular}}
\end{table}

\begin{table}[h]
\centering
\footnotesize
\caption{\textbf{Text encoders: TAP under the closed-form schedule and with validated $(\alpha,\tau)$.} DINOv3-B features, ImageNet / OOD average, 3 seeds; the validated probe is 47.45 / 39.98 at one shot and 75.91 / 59.90 at sixteen. Validation changes the sixteen-shot result by under 0.3 in distribution for every tower.}
\label{tab:text-encoders-val}
\setlength{\tabcolsep}{6pt}
\begin{tabular}{l | c c | c c}
\toprule
 & \multicolumn{2}{c|}{1 shot} & \multicolumn{2}{c}{16 shots} \\
text encoder & schedule & validated & schedule & validated \\
\midrule
SigLIP2-B/16          & 57.66 / 50.87 & 58.48 / 50.72 & 76.94 / 63.21 & 77.14 / 63.06 \\
CLIP-B/16 (default)   & 57.43 / 49.35 & 57.21 / 49.13 & 77.00 / 61.88 & 77.06 / 62.56 \\
Qwen3-Embedding-0.6B  & 48.44 / 40.59 & 49.12 / 42.42 & 76.51 / 61.56 & 76.31 / 61.55 \\
Qwen3-Embedding-4B & 50.24 / 43.30 & 50.09 / 43.34 & 76.86 / 61.95 & 76.85 / 61.80 \\
Qwen3-Embedding-8B & 50.90 / 43.99 & 50.62 / 44.03 & 76.88 / 61.85 & 76.78 / 61.53 \\
mini-GTE              & 46.31 / 38.76 & 48.54 / 42.09 & 76.47 / 61.57 & 76.48 / 61.62 \\
\bottomrule
\end{tabular}
\end{table}

\begin{table}[H]
\captionsetup{width=0.92\linewidth}
\footnotesize
\centering
\caption{\textbf{Linear probes on CLIP and on DINOv3 features, 16-shot ImageNet.} Top-1 accuracy (\%) on ImageNet and the OOD average over ImageNet-V2, -Sketch, -A and -R, the probe's $C$ selected on the validation split, 3-seed means. GFLOPs are the image encoder's forward pass. The self-supervised features are the stronger starting point at every scale; what TAP adds on top of them is Table~\ref{tab:encoders-allk}.}
\vspace{2pt}
\label{tab:encoder-scaling}
\vspace{2pt}

\setlength{\tabcolsep}{7pt}
\begin{tabular}{l l r r r}
\toprule
probe features & image encoder & GFLOPs & ImageNet & OOD avg. \\
\midrule
\multirow{3}{*}{CLIP}
& CLIP-B/32 & 4.5  & 61.90 & 37.28 \\
& CLIP-B/16 & 17.6 & 68.15 & 48.63 \\
& CLIP-L/14 & 80.0 & 75.16 & 63.15 \\
\midrule
\multirow{3}{*}{DINOv3}
& DINOv3-S/16 & 4.5  & 66.39 & 41.49 \\
& DINOv3-B/16 & 17.6 & 75.91 & 59.90 \\
& DINOv3-L/16 & 70.0 & 81.41 & 74.68 \\
\bottomrule
\end{tabular}
\end{table}
\subsection{Transport curves at one shot}
\begin{figure}[h]
    \centering
    \includegraphics[width=\linewidth]{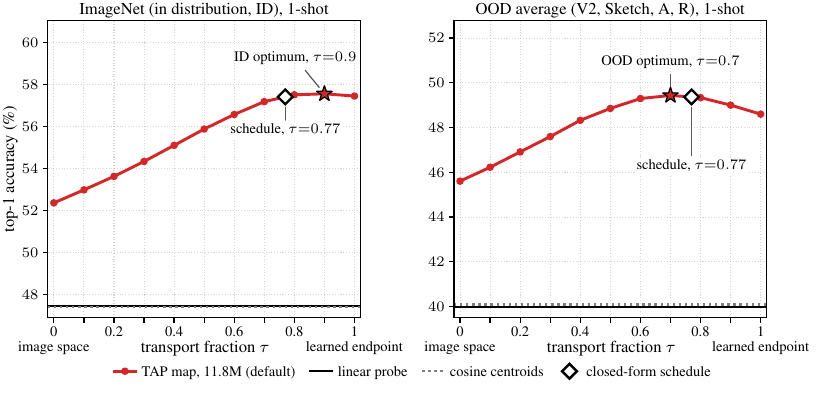}
    \caption{\textbf{Accuracy along the transport fraction $\tau$, ImageNet 1-shot} (TAP's map, 11.8M; $\alpha{=}0.6$ held fixed; 3-seed means, seed std at most 0.6). Same construction as Fig.~\ref{fig:tau}. With one image per class the closed-form prior carries most of the weight, and the curve is above the probe and the centroids at every $\tau$; the optima move to the right ($\tau{=}0.9$ in distribution, $0.7$ under shift) and the collapse at the learned endpoint is mild (0.8 OOD points below the optimum). The schedule's $\tau{=}0.77$ sits between the two optima, within 0.2 of both.}
    \label{fig:tau-k1}
\end{figure}

\subsection{Interpolation geometry: does the path matter?}
\label{subsec:interp}
TAP moves the query and the names along great circles. Table~\ref{tab:interp} keeps the checkpoints and the schedule's $(\alpha,\tau)$ of Table~\ref{tab:main-dino} and changes only how the two endpoints are combined: normalized linear interpolation of the vectors instead of slerp; interpolation of the two endpoint scores, $(1-\tau)\langle\boldsymbol{x},\boldsymbol{x}_c\rangle+\tau\langle\hat{\boldsymbol{x}}_1,\boldsymbol{y}_c\rangle$; and a free mixture of the four similarities between $\{\boldsymbol{x},\hat{\boldsymbol{x}}_1\}$ and $\{\boldsymbol{y}_c,\boldsymbol{x}_c\}$ with weights on the simplex (step $0.1$) selected on the validation split or, as an oracle, on the test set. Every row is mixed with the aligned-name score by the same $\alpha$. Slerp and linear interpolation agree within about $0.1$, so the shape of the path is immaterial; what matters is where transport stops. Interpolating scores rather than vectors is $0.4$--$0.8$ lower in distribution. Reweighting the four similarities on validation does not improve on TAP in distribution ($-0.5$ and $-0.1$) and is $0.5$ better under shift at sixteen shots, the margin that validated $(\alpha,\tau)$ also recovers (62.56, Table~\ref{tab:main-dino}); even test-selected weights gain at most 0.3 in distribution and 0.2 under shift. Little is therefore left for a weighting of the similarities to find beyond the choice of the stopping point. At sixteen shots the test-selected weights are about $0.2$ centroids, $0.5$--$0.6$ transported endpoint and $0.2$--$0.3$ aligned names.

\begin{table}[h]
\centering
\footnotesize
\caption{\textbf{How the endpoints are combined.} ImageNet / OOD average, DINOv3-B, CLIP-B/16 text, 3 seeds; same checkpoints and $(\alpha,\tau)$ as Table~\ref{tab:main-dino}. The last row selects the mixture weights on the test set (analysis only).}
\label{tab:interp}
\setlength{\tabcolsep}{8pt}
\begin{tabular}{l c c}
\toprule
combination of the endpoints & 1 shot ($\tau{=}0.77$) & 16 shots ($\tau{=}0.57$) \\
\midrule
slerp (TAP)                                  & 57.43 / 49.35 & 77.00 / 61.88 \\
normalized linear interpolation              & 57.48 / 49.31 & 76.99 / 61.77 \\
score interpolation                          & 56.66 / 49.11 & 76.63 / 62.00 \\
four-similarity mixture, weights validated   & 56.97 / 49.12 & 76.93 / 62.37 \\
four-similarity mixture, weights test-selected & 57.72 / 49.22 & 77.05 / 62.07 \\
\midrule
full transport                               & 45.27 / 33.98 & 74.87 / 54.08 \\
\bottomrule
\end{tabular}
\end{table}

\subsection{Training length: full and partial transport at every stopping point}
\label{subsec:earlystop}
Table~\ref{tab:earlystop} trains TAP's map for 5, 10, 25 and 50 epochs on 16-shot ImageNet and scores each checkpoint both ways. Used fully, the map is below the probe on both axes at every training length, furthest at 5 epochs, and it closes the gap slowly; stopping training early does not rescue it. Used partially under the schedule, the same checkpoints are above the probe under shift from 5 epochs on and on both axes from 10 epochs on, and gain 1.3 points in distribution from 5 to 50 epochs.

\begin{table}[h]
\centering
\footnotesize
\caption{\textbf{Full and partial transport as a function of training length.} ImageNet 16-shot, DINOv3-B, CLIP-B/16 text, 3 seeds; ImageNet / OOD average. Partial: the schedule's $(\alpha,\tau)$; full: $\tau{=}1$, $\alpha{=}0$. Validated linear probe: 75.91 / 59.90.}
\label{tab:earlystop}
\setlength{\tabcolsep}{8pt}
\begin{tabular}{r c c}
\toprule
epochs & partial transport & full transport \\
\midrule
5  & 75.70 / 61.74 & 67.01 / 48.62 \\
10 & 76.30 / 62.10 & 72.41 / 52.54 \\
25 & 76.80 / 62.01 & 74.41 / 53.70 \\
50 & 77.00 / 61.88 & 74.87 / 54.08 \\
\bottomrule
\end{tabular}
\end{table}

\subsection{Residual-map architecture}
\label{sec:resmlp-ablate}

The residual stack of TAP's learned map (Sec.~\ref{sec:flow}) is two blocks of width 1536. Table~\ref{tab:width} varies the width on 16-shot ImageNet at 3 seeds and replaces the stack by a single residual linear layer. Capacity buys little: from width 768 to 2560, an eightfold increase in parameters, ImageNet moves 0.58 and the OOD average 0.51, and the linear map at 0.6M is 1.9 below the default in distribution while holding its OOD average. Two blocks of width 1536 is the default because it is where the in-distribution curve flattens, not because wider hurts.

\begin{table}[H]
\footnotesize
\centering
\caption{\textbf{Capacity of TAP's map}, ImageNet 16-shot, ImageNet / OOD average, 3 seeds; the first row replaces the MLP by a single residual linear layer trained with the same objective; TAP under the closed-form schedule (val.\,--) and with validated $(\alpha,\tau)$ (val.\,\cmark), the marker of Tables~\ref{tab:by-shot}--\ref{tab:main-dino}. The probe selects $C$ on the validation split.}
\label{tab:width}
\setlength{\tabcolsep}{6pt}
\begin{tabular}{l r c c}
\toprule
width & params (M) & TAP (val.\,--) & TAP (val.\,\cmark) \\
\midrule
linear residual map & 0.6 & 75.12 / 61.88 & 75.62 / 62.96 \\
768  & 3.6  & 76.56 / 61.53 & 76.65 / 62.14 \\
1536 (default) & 11.8 & 77.00 / 61.88 & 77.06 / 62.56 \\
2128 & 21.4 & 77.15 / 62.04 & 77.10 / 62.03 \\
2560 & 30.2 & 77.14 / 62.04 & 77.13 / 62.93 \\
\midrule
linear probe & 0.8 & \multicolumn{2}{c}{75.91 / 59.90} \\
\bottomrule
\end{tabular}
\end{table}

\section{Detailed results}
\label{subsec:detailed_results}

Table~\ref{tab:d11-averages} gives the eleven-dataset mean of every row at every shot count; Tables~\ref{tab:d11-detailed-independent} and~\ref{tab:d11-detailed-probe} give the per-dataset results of TAP and of its combination with the probe, of the matched probe, and of the paired difference between TAP and the probe, with seed standard deviations.

\begin{table*}[t]
\centering
\footnotesize
\caption{\textbf{Few-shot classification on 11 datasets, mean accuracy}. Vision-only rows and TAP use the same frozen DINOv3-B features and support; the probe's $C$ and GDA's shrinkage are selected on the validation split, TAP and the prior mixture use the closed-form schedule of Eq.~\ref{eq:rule}. CLIP rows are published numbers. Bottom: paired gain of TAP (CLIP-B/16 text) over the probe, computed over 11 datasets $\times$ 3 seeds and reported as mean $\pm$ std over seeds of the 11-dataset mean; per-dataset values in Table~\ref{tab:d11-detailed-probe}.}
\label{tab:d11-averages}
\vspace{2pt}
\setlength{\tabcolsep}{3pt}
\resizebox{\linewidth}{!}{%
\begin{tabular}{l l c ccccc}
\toprule
\textbf{method} & \textbf{text encoder} & \textbf{params (M)} & \textbf{1-shot} & \textbf{2-shot} & \textbf{4-shot} & \textbf{8-shot} & \textbf{16-shot} \\
\midrule
\rowcolor{gray!12}\multicolumn{8}{l}{\textit{\textbf{vision only, DINOv3-B}}} \\
Cosine centroids & -- & 86 & 59.69 & 68.52 & 75.60 & 79.55 & 81.96 \\
Linear probe (fixed $C{=}1$) & -- & 86 & 59.99 & 67.50 & 74.17 & 79.40 & 83.39 \\
Linear probe (fixed $C{=}10$) & -- & 86 & 60.11 & 69.91 & 77.62 & 82.41 & 85.63 \\
Linear probe & -- & 86 & 60.02 & 69.96 & 78.08 & 82.82 & 85.77 \\
GDA & -- & 86 & 59.69 & 70.24 & 78.10 & 82.55 & 85.17 \\
\midrule
\rowcolor{gray!12}\multicolumn{8}{l}{\textit{\textbf{jointly trained pair, CLIP-B/16 image tower (context; published numbers)}}} \\
CoOp & CLIP-B/16 & 86+63 & 67.2 & 70.5 & 73.0 & 76.4 & 79.0 \\
TIP-Adapter-F & CLIP-B/16 & 86+63 & \textbf{70.9} & \textbf{73.7} & 75.6 & 78.3 & 80.7 \\
TIMO & CLIP-B/16 & 86+63 & 66.78 & 68.69 & 71.63 & 74.20 & 76.86 \\
ProGrad & CLIP-B/16 & 86+63 & 69.5 & 72.4 & 74.7 & 77.4 & 79.9 \\
\midrule
\rowcolor{gray!12}\multicolumn{8}{l}{\textit{\textbf{text-anchored DINOv3-B}}} \\
Centroids $+$ Procrustes score & CLIP-B/16 & 86+63 & 61.90 & 69.81 & 76.05 & 79.70 & 82.05 \\
Prior mixture (ours) & CLIP-B/16 & 86+63 & 63.00 & 70.64 & 78.08 & 82.82 & 85.78 \\
TAP (ours) & CLIP-B/16 & 86+63 & \textbf{64.73} & 72.79 & 79.27 & 83.14 & 86.09 \\
TAP $+$ cross-modal probe (ours) & CLIP-B/16 & 86+63 & 64.69 & \textbf{72.93} & \textbf{79.68} & \textbf{83.69} & \textbf{86.53} \\
\midrule
$\Delta$ TAP $-$ probe & & & $+4.71 \pm 0.58$ & $+2.83 \pm 0.17$ & $+1.19 \pm 0.07$ & $+0.32 \pm 0.06$ & $+0.32 \pm 0.26$ \\
$\Delta$ (TAP $+$ cross-modal probe) $-$ probe & & & $+4.67 \pm 0.60$ & $+2.97 \pm 0.34$ & $+1.60 \pm 0.08$ & $+0.87 \pm 0.14$ & $+0.76$${}\pm 0.17$ \\
\bottomrule
\end{tabular}}
\end{table*}

\begin{table}[h!]
\centering
\scriptsize
\caption{\textbf{Per-dataset few-shot results on 11 datasets for TAP and for TAP $+$ probe.} Mean $\pm$ std over 3
seeds. The first block is the per-dataset detail of the TAP row of Table~\ref{tab:d11-averages}, under the closed-form
schedule; the second averages TAP's log posterior with the validated linear probe's at equal weight, with $(\alpha,\tau)$
and the probe's $C$ selected on the $\min(K,4)$ split, and has its eleven-dataset mean in
Table~\ref{tab:by-shot-ablations}. The matched probe and the paired gains are in Table~\ref{tab:d11-detailed-probe}.}
\label{tab:d11-detailed-independent}
\vspace{2pt}
\setlength{\tabcolsep}{3pt}
\resizebox{\linewidth}{!}{%
\begin{tabular}{l l c c c c c c}
\toprule
 & \textbf{dataset} & \textbf{1-shot} & \textbf{2-shot} & \textbf{4-shot} & \textbf{8-shot} & \textbf{16-shot} & \textbf{mean} \\
\midrule
\multirow{12}{*}{\rotatebox{90}{TAP, CLIP-B/16}}
& OxfordPets           & $80.04 \pm 2.59$ & $85.55 \pm 1.27$ & $91.19 \pm 1.31$ & $93.71 \pm 0.24$ & $94.44 \pm 0.69$ & 88.99 \\
& DescribableTextures  & $47.62 \pm 3.55$ & $58.16 \pm 1.79$ & $66.13 \pm 1.36$ & $71.55 \pm 0.33$ & $76.36 \pm 1.53$ & 63.96 \\
& EuroSAT              & $65.42 \pm 4.27$ & $72.91 \pm 5.50$ & $83.43 \pm 1.49$ & $88.27 \pm 1.82$ & $91.09 \pm 0.40$ & 80.22 \\
& Caltech101           & $87.86 \pm 1.49$ & $92.47 \pm 2.05$ & $96.06 \pm 0.55$ & $97.03 \pm 0.51$ & $97.66 \pm 0.32$ & 94.22 \\
& FGVCAircraft         & $37.10 \pm 0.03$ & $46.48 \pm 1.69$ & $57.28 \pm 0.32$ & $64.05 \pm 0.27$ & $72.54 \pm 1.68$ & 55.49 \\
& UCF101               & $61.51 \pm 2.30$ & $70.25 \pm 0.47$ & $77.04 \pm 1.07$ & $82.15 \pm 1.22$ & $84.71 \pm 0.56$ & 75.13 \\
& OxfordFlowers        & $97.75 \pm 0.79$ & $99.40 \pm 0.17$ & $99.76 \pm 0.11$ & $99.80 \pm 0.08$ & $99.85 \pm 0.02$ & 99.31 \\
& StanfordCars         & $62.26 \pm 2.20$ & $76.54 \pm 0.93$ & $84.50 \pm 1.03$ & $89.37 \pm 0.07$ & $92.27 \pm 0.11$ & 80.99 \\
& Food101              & $63.59 \pm 1.24$ & $73.09 \pm 0.49$ & $79.16 \pm 0.46$ & $82.93 \pm 0.39$ & $86.09 \pm 0.36$ & 76.97 \\
& SUN397               & $51.49 \pm 1.55$ & $60.50 \pm 0.65$ & $66.69 \pm 0.22$ & $71.40 \pm 0.33$ & $75.00 \pm 0.21$ & 65.02 \\
& ImageNet             & $57.43 \pm 0.15$ & $65.34 \pm 0.31$ & $70.69 \pm 0.14$ & $74.30 \pm 0.28$ & $77.00 \pm 0.19$ & 68.95 \\
\cmidrule(l){2-8}
& \textbf{mean} & \textbf{64.73} & \textbf{72.79} & \textbf{79.27} & \textbf{83.14} & \textbf{86.09} & \textbf{77.20} \\
\midrule
\multirow{12}{*}{\rotatebox{90}{TAP (val.) $+$ probe (val.)}}
& OxfordPets           & $79.75 \pm 3.12$ & $85.41 \pm 1.67$ & $91.18 \pm 1.23$ & $93.96 \pm 0.07$ & $94.55 \pm 0.45$ & 88.97 \\
& DescribableTextures  & $46.81 \pm 2.19$ & $58.39 \pm 1.55$ & $65.92 \pm 1.14$ & $72.62 \pm 0.40$ & $77.36 \pm 0.98$ & 64.22 \\
& EuroSAT              & $66.27 \pm 4.10$ & $73.41 \pm 4.40$ & $83.83 \pm 2.19$ & $88.76 \pm 1.16$ & $90.29 \pm 1.25$ & 80.51 \\
& Caltech101           & $87.59 \pm 1.48$ & $92.55 \pm 2.23$ & $96.06 \pm 0.47$ & $97.04 \pm 0.46$ & $97.76 \pm 0.27$ & 94.20 \\
& FGVCAircraft         & $36.60 \pm 0.23$ & $47.64 \pm 0.69$ & $59.59 \pm 0.11$ & $68.30 \pm 0.24$ & $76.89 \pm 0.91$ & 57.80 \\
& UCF101               & $61.38 \pm 1.51$ & $70.13 \pm 0.83$ & $77.51 \pm 1.31$ & $82.18 \pm 1.51$ & $84.80 \pm 0.41$ & 75.20 \\
& OxfordFlowers        & $97.73 \pm 0.47$ & $99.38 \pm 0.12$ & $99.61 \pm 0.15$ & $99.76 \pm 0.04$ & $99.45 \pm 0.15$ & 99.18 \\
& StanfordCars         & $60.57 \pm 2.14$ & $76.35 \pm 0.92$ & $84.85 \pm 1.22$ & $89.57 \pm 0.30$ & $92.50 \pm 0.16$ & 80.77 \\
& Food101              & $63.33 \pm 1.05$ & $72.09 \pm 0.94$ & $79.51 \pm 0.32$ & $83.08 \pm 0.46$ & $86.38 \pm 0.38$ & 76.88 \\
& SUN397               & $51.18 \pm 0.67$ & $60.44 \pm 0.86$ & $67.11 \pm 0.31$ & $71.86 \pm 0.23$ & $75.04 \pm 0.14$ & 65.13 \\
& ImageNet             & $56.38 \pm 0.14$ & $64.93 \pm 0.73$ & $70.71 \pm 0.28$ & $74.53 \pm 0.11$ & $77.22 \pm 0.24$ & 68.75 \\
\cmidrule(l){2-8}
& \textbf{mean} & \textbf{64.33} & \textbf{72.79} & \textbf{79.63} & \textbf{83.79} & \textbf{86.57} & \textbf{77.42} \\
\bottomrule
\end{tabular}}
\end{table}

\begin{table}[t]
\centering
\scriptsize
\caption{\textbf{Per-dataset results for the matched linear probe on DINOv3-B, and the paired gain of TAP (CLIP-B/16 text) and of TAP (validated) + Cross-modal probe over it.} Mean $\pm$ std over 3 seeds; the gain is computed seed by seed on the same support set.}
\label{tab:d11-detailed-probe}
\vspace{2pt}
\setlength{\tabcolsep}{3pt}
\resizebox{\linewidth}{!}{%
\begin{tabular}{l l c c c c c c}
\toprule
 & \textbf{dataset} & \textbf{1-shot} & \textbf{2-shot} & \textbf{4-shot} & \textbf{8-shot} & \textbf{16-shot} & \textbf{mean} \\
\midrule
\multirow{12}{*}{\rotatebox{90}{Linear probe (validated)}}
& OxfordPets           & $73.95 \pm 3.25$ & $81.85 \pm 1.15$ & $89.75 \pm 1.45$ & $93.31 \pm 0.38$ & $94.19 \pm 0.52$ & 86.61 \\
& DescribableTextures  & $46.89 \pm 3.96$ & $56.48 \pm 1.74$ & $66.00 \pm 0.59$ & $72.50 \pm 0.55$ & $77.23 \pm 1.41$ & 63.82 \\
& EuroSAT              & $60.33 \pm 2.56$ & $68.14 \pm 7.18$ & $82.14 \pm 2.71$ & $87.20 \pm 1.54$ & $89.22 \pm 1.27$ & 77.40 \\
& Caltech101           & $86.50 \pm 1.13$ & $92.35 \pm 2.72$ & $96.20 \pm 0.39$ & $97.04 \pm 0.64$ & $97.67 \pm 0.12$ & 93.95 \\
& FGVCAircraft         & $34.27 \pm 0.65$ & $46.17 \pm 1.04$ & $57.48 \pm 0.25$ & $66.46 \pm 0.45$ & $74.83 \pm 0.95$ & 55.84 \\
& UCF101               & $58.42 \pm 1.19$ & $69.17 \pm 0.72$ & $76.83 \pm 0.52$ & $82.31 \pm 0.99$ & $84.53 \pm 0.58$ & 74.25 \\
& OxfordFlowers        & $97.29 \pm 0.74$ & $99.47 \pm 0.28$ & $99.77 \pm 0.06$ & $99.80 \pm 0.08$ & $99.84 \pm 0.08$ & 99.23 \\
& StanfordCars         & $53.43 \pm 1.34$ & $70.47 \pm 1.00$ & $80.06 \pm 1.27$ & $86.83 \pm 0.33$ & $90.88 \pm 0.10$ & 76.33 \\
& Food101              & $56.98 \pm 1.68$ & $69.75 \pm 0.85$ & $78.32 \pm 0.82$ & $82.54 \pm 0.43$ & $85.49 \pm 0.32$ & 74.61 \\
& SUN397               & $44.72 \pm 1.15$ & $56.61 \pm 0.45$ & $64.73 \pm 0.38$ & $70.45 \pm 0.23$ & $73.73 \pm 0.31$ & 62.05 \\
& ImageNet             & $47.45 \pm 0.67$ & $59.05 \pm 0.74$ & $67.57 \pm 0.27$ & $72.63 \pm 0.35$ & $75.91 \pm 0.28$ & 64.52 \\
\cmidrule(l){2-8}
& \textbf{mean} & \textbf{60.02} & \textbf{69.96} & \textbf{78.08} & \textbf{82.82} & \textbf{85.77} & \textbf{75.33} \\
\midrule
\multirow{12}{*}{\rotatebox{90}{$\Delta$ TAP $-$ probe, paired}}
& OxfordPets           & $+6.09 \pm 0.69$ & $+3.70 \pm 0.54$ & $+1.44 \pm 0.54$ & $+0.40 \pm 0.61$ & $+0.25 \pm 0.40$ & $+2.37$ \\
& DescribableTextures  & $+0.73 \pm 0.50$ & $+1.67 \pm 0.85$ & $+0.14 \pm 0.98$ & $-0.95 \pm 0.87$ & $-0.87 \pm 0.12$ & $+0.15$ \\
& EuroSAT              & $+5.09 \pm 3.91$ & $+4.77 \pm 1.69$ & $+1.28 \pm 1.25$ & $+1.07 \pm 0.45$ & $+1.88 \pm 1.65$ & $+2.82$ \\
& Caltech101           & $+1.35 \pm 0.37$ & $+0.12 \pm 0.68$ & $-0.14 \pm 0.37$ & $-0.01 \pm 0.22$ & $-0.01 \pm 0.43$ & $+0.26$ \\
& FGVCAircraft         & $+2.83 \pm 0.63$ & $+0.31 \pm 2.45$ & $-0.20 \pm 0.24$ & $-2.41 \pm 0.71$ & $-2.29 \pm 1.56$ & $-0.35$ \\
& UCF101               & $+3.09 \pm 1.20$ & $+1.08 \pm 0.50$ & $+0.20 \pm 0.56$ & $-0.16 \pm 0.23$ & $+0.19 \pm 0.32$ & $+0.88$ \\
& OxfordFlowers        & $+0.46 \pm 0.27$ & $-0.07 \pm 0.23$ & $-0.01 \pm 0.05$ & $+0.00 \pm 0.08$ & $+0.01 \pm 0.10$ & $+0.08$ \\
& StanfordCars         & $+8.83 \pm 1.50$ & $+6.07 \pm 1.07$ & $+4.44 \pm 0.24$ & $+2.54 \pm 0.34$ & $+1.39 \pm 0.21$ & $+4.65$ \\
& Food101              & $+6.61 \pm 0.45$ & $+3.34 \pm 0.47$ & $+0.84 \pm 0.50$ & $+0.39 \pm 0.04$ & $+0.60 \pm 0.29$ & $+2.35$ \\
& SUN397               & $+6.77 \pm 0.41$ & $+3.89 \pm 0.35$ & $+1.96 \pm 0.16$ & $+0.95 \pm 0.15$ & $+1.27 \pm 0.25$ & $+2.97$ \\
& ImageNet             & $+9.98 \pm 0.56$ & $+6.29 \pm 0.44$ & $+3.12 \pm 0.13$ & $+1.67 \pm 0.14$ & $+1.09 \pm 0.09$ & $+4.43$ \\
\cmidrule(l){2-8}
& \textbf{mean} & \textbf{$+4.71$} & \textbf{$+2.83$} & \textbf{$+1.19$} & \textbf{$+0.32$} & \textbf{$+0.32$} & \textbf{$+1.87$} \\
\midrule
\multirow{12}{*}{\rotatebox{90}{\shortstack{$\Delta$ TAP + Cross-modal\\probe $-$ probe, paired}}}
& OxfordPets           & $+5.80 \pm 0.67$ & $+3.59 \pm 0.93$ & $+1.39 \pm 0.35$ & $+0.62 \pm 0.35$ & $+0.34 \pm 0.12$ & $+2.35$ \\
& DescribableTextures  & $+0.77 \pm 0.92$ & $+2.17 \pm 1.78$ & $+0.04 \pm 0.65$ & $-0.02 \pm 0.95$ & $-0.14 \pm 0.48$ & $+0.56$ \\
& EuroSAT              & $+6.16 \pm 4.15$ & $+4.70 \pm 2.67$ & $+1.79 \pm 0.58$ & $+1.54 \pm 0.43$ & $+1.44 \pm 1.20$ & $+3.13$ \\
& Caltech101           & $+1.08 \pm 0.55$ & $+0.07 \pm 0.47$ & $-0.04 \pm 0.46$ & $+0.01 \pm 0.16$ & $+0.12 \pm 0.39$ & $+0.25$ \\
& FGVCAircraft         & $+3.10 \pm 0.57$ & $+1.20 \pm 1.58$ & $+1.73 \pm 0.28$ & $+1.18 \pm 0.84$ & $+1.41 \pm 0.42$ & $+1.72$ \\
& UCF101               & $+2.88 \pm 0.72$ & $+0.99 \pm 0.54$ & $+0.70 \pm 0.88$ & $-0.54 \pm 0.95$ & $+0.22 \pm 0.23$ & $+0.85$ \\
& OxfordFlowers        & $+0.49 \pm 0.28$ & $-0.12 \pm 0.23$ & $-0.18 \pm 0.23$ & $-0.03 \pm 0.05$ & $-0.15 \pm 0.16$ & $+0.00$ \\
& StanfordCars         & $+7.65 \pm 2.09$ & $+6.64 \pm 1.66$ & $+4.84 \pm 0.20$ & $+2.84 \pm 0.11$ & $+1.64 \pm 0.29$ & $+4.72$ \\
& Food101              & $+6.67 \pm 0.41$ & $+2.90 \pm 1.65$ & $+1.32 \pm 0.45$ & $+0.49 \pm 0.55$ & $+0.77 \pm 0.29$ & $+2.43$ \\
& SUN397               & $+7.02 \pm 0.36$ & $+4.15 \pm 0.66$ & $+2.59 \pm 0.22$ & $+1.45 \pm 0.18$ & $+1.36 \pm 0.25$ & $+3.31$ \\
& ImageNet             & $+9.77 \pm 1.20$ & $+6.44 \pm 0.18$ & $+3.41 \pm 0.11$ & $+2.00 \pm 0.27$ & $+1.32 \pm 0.21$ & $+4.59$ \\
\cmidrule(l){2-8}
& \textbf{mean} & \textbf{$+4.67$} & \textbf{$+2.97$} & \textbf{$+1.60$} & \textbf{$+0.87$} & \textbf{$+0.76$} & \textbf{$+2.17$} \\
\bottomrule
\end{tabular}}
\end{table}
\section{Orthogonal Procrustes: degenerate cases}
\label{sec:op-details}

\paragraph{Rank deficiency ($C<D_\txt$).} On DTD, Pets and EuroSAT the number of classes is below the text dimension, so $\mathbf{M}=\mathbf{X}^\top\mathbf{T}$ has rank at most $C$. We do not truncate the SVD: the singular vectors of the zero singular values form an arbitrary orthonormal completion, every such completion minimizes Eq.~\ref{eq:op}, and $\mathbf{W}^\star$ remains a full isometry. The support determines how the $\rank(\mathbf{M})$ text directions it spans are placed in the visual space; the remaining directions are embedded orthonormally in a data-independent orientation and do not affect the class similarities, which involve only the $C$ prototypes.

\paragraph{Equal dimensions ($D_\txt=D_\img$).} Here $\mathbf{W}^\star$ is square and could include a reflection. We restrict it to a proper rotation: if $\det(\mathbf{V}\mathbf{U}^\top)<0$, we flip the sign of the singular vector with the smallest singular value. With DINOv3-B this applies to SigLIP2 and mini-GTE text; CLIP-B/16 text (512-d) is unaffected.

\paragraph{Dimension reduction ($D_\txt>D_\img$).} This case arises only for DINOv3-B ($D_\img=768$) with Qwen3-Embedding-0.6B ($D_\txt=1024$), -4B (2560) and -8B (4096); mini-GTE and SigLIP2 text are 768-d, so with DINOv3-B the map is square, and CLIP-B/16 text (512-d) gives the isometric-embedding case of Eq.~\ref{eq:op}. We keep the SVD solution $\mathbf{W}^\star=\mathbf{V}\mathbf{U}^\top$, now with orthonormal rows ($\mathbf{W}\mathbf{W}^\top=\mathbf{I}_{D_\img}$). Under this constraint $\|\mathbf{T}\mathbf{W}^\top\|_F^2$ is no longer constant, so $\mathbf{W}^\star$ maximizes the cross term $\mathrm{tr}(\mathbf{W}\mathbf{T}^\top\mathbf{X})$ rather than minimizing the least-squares objective of Eq.~\ref{eq:op}; it is the standard semi-orthogonal Procrustes solution and is the map we use. It projects the text space onto a $D_\img$-dimensional subspace before rotating it, so only the geometry within that subspace is preserved, and the renormalization in Eq.~\ref{eq:post_OP} is no longer a no-op.

\section{Visualizations}\label{sec:visualizations}

\subsection{Transport trajectories}
\label{app:viz_traj}

Fig.~\ref{fig:teaser} shows the actual 768-d states projected with one fixed linear map (PCA on the class means of both modalities at the start and at the end of the two paths and on the support means), so distances along a path are faithful up to the projection; the projection preserves the modality-axis motion of the names at near full scale while compressing the within-class spread into a small blob, which is why a class name can appear one or two blob radii from its squares although it sits inside the class in 768-d. It uses the same construction on StanfordCars, where at 16 shots the alignment cosine is $\rho{=}0.78$ and the closed-form schedule of Eq.~\ref{eq:rule} gives $\tau{=}0.79$. Data and plotting scripts are released with the code (\texttt{figs/teaser/make\_teaser\_tap.py} for Fig.~\ref{fig:teaser}).

\end{document}